\documentclass[11pt]{article}

\usepackage[margin=0.95in]{geometry}
\usepackage{iftex}
\ifpdftex
  \usepackage[T1]{fontenc}
  \usepackage[utf8]{inputenc}
\fi
\usepackage{lmodern}
\usepackage{microtype}
\usepackage{amsmath,amssymb,amsfonts}
\usepackage{booktabs}
\usepackage{multirow}
\usepackage{graphicx}
\usepackage{xcolor}
\usepackage{enumitem}
\usepackage{algorithm}
\usepackage{algorithmic}
\usepackage[round]{natbib}
\usepackage{caption}
\usepackage[colorlinks=true,linkcolor=blue!60!black,citecolor=teal!60!black,urlcolor=blue!60!black]{hyperref}

\newcommand{\R}{\mathbb{R}}

\newcommand{\Keff}{K_{\mathrm{eff}}}
\newcommand{\Teff}{T_{\mathrm{eff}}}
\newcommand{\tprobe}{t_{\mathrm{probe}}}
\newcommand{\Hprobe}{H_{\mathrm{probe}}}
\newcommand{\sparsemax}{\operatorname{sparsemax}}
\newcommand{\softmax}{\operatorname{softmax}}

\title{\textbf{Scaling Latent Width: Dynamic-Width Looped Transformers\\for Non-Monotonic Constraint Satisfaction}}

\author{Yixin~Wu$^{1}$,~Haipeng~Li$^{2,*}$,~Jin~Ning$^{1}$%
\thanks{$^{1}$Yixin Wu and Jin Ning are with the College
of Computer Science and Cyber Security (Pilot Software College), Chengdu
University of Technology, Chengdu 610059, China.}%
\thanks{$^{2}$Haipeng Li is with the Institute of Sedimentary Geology,
Chengdu University of Technology, Chengdu 610059, China.}%
}

\date{}

\begin{document}
\maketitle

\begin{abstract}
Scaling test-time computation in Transformers has focused on two primary axes: lengthening explicit textual Chain-of-Thought (CoT) trajectories and deepening single-track latent recurrence in Looped Transformers. We investigate an orthogonal third axis---\textbf{latent width}---via the \textbf{Dynamic-Width Looped Block (DWLB)}, an architecture that evolves $K$ spatially isolated parallel hypothesis slots $[B, K, L, D]$ under shared weights, coordinates them via a lightweight cross-slot attention workspace, and collapses per-variable predictions locally via Sparsemax.

Using controlled experiments from a monotonic synthetic graph pathfinding task (PathStar) through three structurally diverse non-monotonic constraint satisfaction problems (CSPs)---Sudoku-Extreme (2D grid), irregular Graph 4-Coloring (GCol-40, zero grid prior), and unbiased phase-transition Random 3-SAT (3-SAT-16, zero initial clues, $m/n=4.25$)---we establish three central findings:
(1) \emph{Task boundary}: On monotonic backward-lookup tasks such as PathStar, single-track recurrence ($60.26\%$ OOD-Width EM) is uniquely optimal, whereas multi-slot representations collapse to identity ($\cos=1.000$) and learned training-time gates close ($\Keff=1.00$).
(2) \emph{Longitudinal depth collapse vs.\ latent width}: Under iso-FLOPs and iso-parameter budgets ($\sim$1.8M parameters) on non-monotonic CSPs, deepening a single track to $T=48$ loops yields diminishing returns on Sudoku-Extreme ($52.09\%$ EM, blank accuracy dropping from $79.63\%$ to $78.00\%$) and triggers catastrophic degradation on irregular topologies (GCol-40: $92.85\% \to 78.55\%$; 3-SAT-16: $72.92\% \to 62.15\%$), while widening $d_{\mathrm{model}}$ to $512$ ($3.67\times$ parameters) overfits ($46.98\%$). In contrast, expanding latent width to $K=4$ slots with a simplified \emph{repulsion-free} Winner-Take-All objective surges to $\mathbf{62.91\%}$ on Sudoku-Extreme, $\mathbf{98.55\%}$ on GCol-40, and $\mathbf{93.50\%}$ on 3-SAT-16, while spontaneously inducing a two-phase transition from shared deterministic deduction ($\cos \approx 0.97\text{--}0.997$) to smooth hypothesis divergence ($\cos \to 0.62\text{--}0.77$).
(3) \emph{Hardware-realized dynamic routing}: Replacing short-sequence $K{=}4$ scaled dot-product attention with layout-native \texttt{einsum} yields an $\mathbf{8.4\times}$ workspace kernel speedup, and zero-parameter step-2 probe entropy routing (AUROC $0.910$ on Sudoku, $0.919$ on GCol) enables sample-level batch partitioning that dominates both FLOPs and compiled GPU wall-clock Pareto frontiers (e.g., $96.30\%$ on GCol-40 at $8.4\,\mathrm{ms}$/256---$2.18\times$ faster than $T{=}48$ and $2.45\times$ faster than static $K{=}4$). Finally, we characterize the zero-clue routing boundary on 3-SAT-16 ($\text{AUROC}=0.427$) and outline concrete architectural implications for next-generation reasoning LLMs.
\end{abstract}

\section{Introduction}
\label{sec:intro}

Recent advances in neural reasoning have demonstrated that allocating additional computation at inference time---rather than solely scaling static pretraining parameters---dramatically expands problem-solving capability~\citep{wei2022chain,deepseek2025r1}. Current test-time scaling paradigms predominantly explore two dimensions. The first is \emph{explicit token-space extension}, generating long natural-language Chains-of-Thought (CoT)~\citep{wei2022chain,deepseek2025r1} or tree-structured verbal search~\citep{yao2023tree}. While versatile, explicit verbalization suffers from the low bandwidth of 1D token sequences when juggling tightly coupled combinatorial constraints~\citep{bachmann2024pitfalls,hao2024coconut}. The second is \emph{longitudinal latent depth}, reusing a shared Transformer block iteratively in continuous space over $T$ recurrent steps~\citep{dehghani2019universal,giannou2023looped,geiping2025scaling,zhu2025ouro,bae2025mor,wang2025hrm}.

Despite strong progress in recurrent-depth Transformers, a fundamental representational bottleneck persists: \emph{single-track hidden states}. At every recurrent step $t$, a standard looped Transformer compresses all active hypotheses into a single tensor $h^{(t)} \in \R^{B \times L \times D}$. When a constraint satisfaction problem (CSP) exhibits non-monotonic branching---for example, when an undecided cell admits mutually exclusive assignments $\{3,7\}$ whose consequences propagate across dozens of constraints before revealing a contradiction---maintaining multiple competing continuations inside one residual stream forces nonlinear superposition interference~\citep{hao2024coconut}. Moreover, errors accumulated on an early commitment cannot easily be isolated from alternative branches; instead, iterating a single-track network deeper can amplify drift or over-smooth discrete distinctions.

\begin{table}[t]
\centering
\caption{Architectural taxonomy comparing compute-scaling dimensions across Transformer paradigms. Unlike Mixture-of-Experts (which parallelizes parameters before summing back into a single hidden state) and Looped Transformers (which iterate depth on a single track), DWLB scales \emph{state parallelism} under shared weights.}
\label{tab:taxonomy}
\resizebox{\textwidth}{!}{%
\begin{tabular}{p{2.35cm}p{2.60cm}p{2.70cm}p{2.80cm}p{3.25cm}}
\toprule
\textbf{Dimension} & \textbf{Standard Transformer} & \textbf{Mixture-of-Experts (MoE)} & \textbf{Looped Transformer} & \textbf{DWLB (Ours)} \\
\midrule
Compute Paradigm & Fixed $L$-layer feedforward map & Sparse routing to expert FFN weights & Weight sharing; longitudinal depth ($T$ loops) & Weight sharing; parallel multi-slot recurrence \\
Hidden State & Single track $[B,L,D]$ & Single track $[B,L,D]$ (summed per layer) & Single track $[B,L,D]$ (superposition risk) & Isolated slot pool $[B,K,L,D]$ \\
Scaling Bottleneck & Widening $d_{\mathrm{model}}$ overfits (Table~\ref{tab:main_csp}) & Parameter \& HBM memory bloat & Depth collapse on irregular CSPs ($T{=}48$) & Memory linear in active wide fraction \\
Cross-Branch Interaction & Mixed inside single stream & None across persistent states & Single-track self-refinement & Low-bw \texttt{CrossSlotWorkspace} \\
Readout / Fusion & Linear head & Token-wise weighted expert sum & Final-step linear head & Local cell/node Sparsemax + WTA \\
Dynamic Compute & Uniform across inputs & Learned token router (load-balance sensitivity) & Learned halt gate (early-exit collapse risk) & Zero-param step-2 entropy + batch split \\
\bottomrule
\end{tabular}}
\end{table}

\begin{figure}[t]
    \centering
    \includegraphics[width=\textwidth]{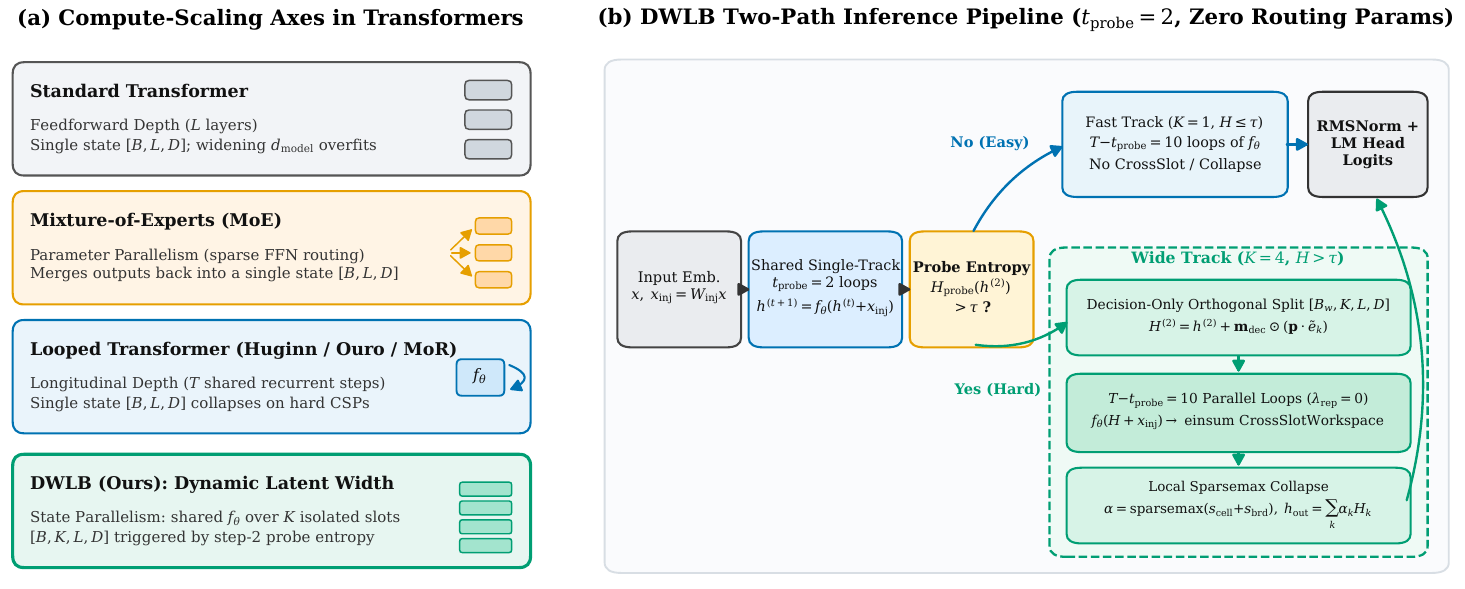}
    \caption{\textbf{Conceptual Taxonomy and DWLB Execution Pipeline.} (a) Standard feedforward depth, MoE parameter parallelism, and looped longitudinal depth all operate on a single $[B,L,D]$ state trajectory; DWLB introduces state parallelism over $K$ isolated tracks under shared weights. (b) Exact two-path DWLB inference: all inputs share $\tprobe=2$ single-track iterations, after which normalized blank/decision entropy $\Hprobe(h^{(2)})$ partitions the batch between a fast $K{=}1$ tail and an orthogonally split $K{=}4$ multi-slot tail fused locally via Sparsemax.}
    \label{fig:arch}
\end{figure}

In this work, we propose and empirically dissect a third, orthogonal axis for test-time computation: \textbf{dynamic latent width} (Table~\ref{tab:taxonomy}, Figure~\ref{fig:arch}a). Rather than widening parameters or deepening a single trajectory, our \textbf{Dynamic-Width Looped Block (DWLB)} instantiates $K$ spatially isolated latent tracks $H^{(t)} \in \R^{B \times K \times L \times D}$ processed in parallel by a shared recurrent Transformer core $f_\theta$, coupled through a lightweight \texttt{CrossSlotWorkspace} module and fused locally at each variable or cell via Sparsemax projection~\citep{martins2016sparsemax}.

Crucially, evaluating DWLB across four contrasting algorithmic regimes yields a clean scientific boundary rather than a generic claim of universal superiority. On monotonic backward-lookup graphs (\textsc{PathStar}), single-track looping is already optimal and multi-slot branches collapse. On three hard non-monotonic CSP benchmarks---\textsc{Sudoku-Extreme}, irregular Graph 4-Coloring (\textsc{GCol-40}), and phase-transition Random 3-SAT (\textsc{3-SAT-16})---controlled iso-FLOPs and iso-parameter comparisons uncover a sharp \emph{longitudinal depth collapse vs.\ latent width scaling law}: increasing single-track loop depth $T$ from $12$ to $48$ degrades performance on irregular topologies by $10.8\text{--}14.3$ percentage points (pp), whereas expanding latent width to $K{=}4$ breaks the single-track ceiling by $\mathbf{+10.4}$ to $\mathbf{+31.4\text{ pp}}$.

Furthermore, three surprising practical lessons emerge from our ablations and systems profiling:
\begin{enumerate}[leftmargin=1.5em,itemsep=2pt]
    \item \textbf{Occam's Razor on divergence objectives:} Removing explicit inter-slot repulsion regularization ($\lambda_{\mathrm{rep}}=0$) simplifies training to Cross-Entropy plus soft Winner-Take-All (WTA) loss while \emph{improving} \textsc{Sudoku-Extreme} Exact Match by $+2.20\text{ pp}$ ($60.32\% \to 62.52\%$) and spontaneously producing a smooth two-phase trajectory from consensus constraint propagation to hypothesis branching.
    \item \textbf{Training-time gates collapse, while early entropy separates difficulty cleanly:} Learned Gumbel/Sigmoid slot gates in \textsc{PathStar} suffered premature shutdown ($\Keff=1.00$), and dynamic tensor masking fails to accelerate GPUs. Instead, evaluating normalized predictive entropy after just $\tprobe=2$ shared single-track loops requires \emph{zero} routing parameters, achieves $\text{AUROC}>0.90$ on clue-anchored CSPs (\textsc{Sudoku}: $0.910$; \textsc{GCol}: $0.919$), and enables physical batch partitioning that beats single-track baselines in real GPU wall-clock latency.
    \item \textbf{Short-sequence attention systems bottleneck:} PyTorch Profiling reveals that calling standard SDPA across length-$K{=}4$ slot dimensions triggers $64\times 64$ CUTLASS tile padding, running $5.6\times$ slower than 24 intra-slot FlashAttention layers~\citep{dao2022flashattention}. An algebraically equivalent layout-native \texttt{einsum} reformulation runs $8.4\times$ faster ($18.10\text{ ms} \to 2.16\text{ ms}$), unlocking dual Pareto dominance in both FLOPs and wall-clock time.
\end{enumerate}

Our contributions are summarized as follows:
\begin{itemize}[leftmargin=1.5em,itemsep=2pt]
    \item We introduce \textbf{DWLB}, a weight-shared multi-slot recurrent architecture with blank/decision-only orthogonal initialization, \texttt{einsum}-accelerated cross-slot communication, local Sparsemax collapse, and zero-parameter early-entropy dynamic width routing (Section~\ref{sec:method}).
    \item We establish both the \emph{negative boundary} on monotonic backtracking (\textsc{PathStar}, Section~\ref{sec:motivation}) and the \emph{longitudinal depth collapse vs.\ latent width law} across \textsc{Sudoku-Extreme}, \textsc{GCol-40}, and \textsc{3-SAT-16} under strict iso-FLOPs and iso-parameter controls (Sections~\ref{sec:setup}--\ref{sec:results}).
    \item We prove via single-factor ablations and causal intervention probes that DWLB performs genuine local constraint assembly---not post-hoc ensembling---boosting \textsc{Sudoku-Extreme} hard/extreme performance by $+24.4\text{ pp}$ over the best individual slot while maintaining $100.00\%$ clue consistency (Section~\ref{sec:mechanisms}).
    \item We diagnose and eliminate the $K{=}4$ SDPA kernel bottleneck ($1.46\times$ compiled end-to-end speedup), demonstrate real GPU latency Pareto dominance on clue-anchored CSPs, and document the zero-clue entropy limitation on \textsc{3-SAT-16} (Section~\ref{sec:systems}).
    \item We synthesize these findings into an architectural roadmap and reality check for reasoning Large Language Models (LLMs), detailing how latent width complements CoT and recurrent depth and identifying cross-slot KV cache management as the central systems challenge for autoregressive scaling (Section~\ref{sec:llm_outlook}).
\end{itemize}

\section{Motivation and Task Boundary: Monotonic Backtracking vs.\ Non-Monotonic Constraints}
\label{sec:motivation}

Before applying multi-slot recurrence to combinatorial reasoning, we first examine where state parallelism is unnecessary or counterproductive. Consider the directed graph pathfinding task \textsc{PathStar}~\citep{bachmann2024pitfalls}, in which an instance provides $B$ equal-length directed arms radiating from a start node $v_{\mathrm{start}}$, only one of which terminates at a queried goal $v_{\mathrm{target}}$, formatted as a causal sequence $\langle\mathrm{G}\rangle\text{ edges }\langle\mathrm{Q}\rangle\; v_{\mathrm{start}}\; v_{\mathrm{target}} \langle\mathrm{ANS}\rangle$.

Although forward traversal from $v_{\mathrm{start}}$ faces a $B$-way branching factor, \emph{every node in a PathStar tree has strict in-degree at most $1$}. Given $v_{\mathrm{target}}$ in the query, backward tracing from $v_{\mathrm{target}}$ to $v_{\mathrm{start}}$ is completely deterministic and unambiguous. A single-track Looped Transformer can resolve the unique path by attending backward one hop per recurrent step without maintaining competing candidate paths.

To test this hypothesis empirically, we trained five causal Transformer architectures on \textsc{PathStar} with training graphs of $B \in \{2,3,4\}$ branches and arm lengths $L \in \{2,3,4\}$, evaluated on in-distribution (ID) graphs, OOD-Depth ($L \in \{5,6\}$), and OOD-Width ($B \in \{5,6,7,8\}$, $5{,}000$ instances). Complete Phase-1 through Round-4 (V4) results and probing protocols appear in Appendix~\ref{app:pathstar}; Table~\ref{tab:pathstar_concise} summarizes the decisive diagnostic pattern:

\begin{table}[t]
\centering
\caption{\textbf{Monotonic Task Boundary on PathStar.} Single-track \texttt{fixed\_looped\_v2} dominates OOD-Width generalization with $6.59\mathrm{M}$ parameters. Adding $K=4$ slots with repulsion collapses into a single degenerate vector (V3: cosine similarity $1.000$, causal slot switch $0.10\%$), while learned per-token width gates learn to shut off completely ($\Keff=1.00$ in V4) at $4.9\times$ wall-clock latency.}
\label{tab:pathstar_concise}
\resizebox{\textwidth}{!}{%
\begin{tabular}{lrrrrrrr}
\toprule
\textbf{Model} & \textbf{Params} & \textbf{ID EM} & \textbf{OOD-D} & \textbf{OOD-W} & $\Keff$ & \textbf{Causal Switch} & \textbf{ms/bat} \\
\midrule
\texttt{standard\_transformer} (16L) & 50.38M & 86.20\% & 0.00\% & 13.22\% & 1.00 & --- & 183.5 \\
\texttt{fixed\_looped} (Phase-1, $T{=}8$) & 6.59M & 100.00\% & 3.02\% & 54.70\% & 1.00 & --- & 184.6 \\
\texttt{fixed\_looped\_v2} ($T{=}8$) & 6.59M & \textbf{100.00\%} & \textbf{15.44\%} & \textbf{60.26\%} & 1.00 & --- & \textbf{171.6} \\
\midrule
\texttt{static\_multi\_slot\_v2} ($K{=}4$) & 7.12M & 100.00\% & 0.00\% & 20.28\% & 4.00 & --- & 690.5 \\
\texttt{static\_multi\_slot\_v3} ($K{=}4$) & 7.12M & 99.96\% & 0.02\% & 21.72\% & 4.00 & 0.10\% ($\cos{=}1.000$) & 717.7 \\
\texttt{dwlb\_v3} (learned gate) & 7.19M & 88.46\% & 0.72\% & 25.12\% & 1.00 & --- & 784.8 \\
\texttt{dwlb\_v4} (learned gate) & 7.19M & 99.92\% & 0.02\% & 37.42\% & 1.00 & 0.00\% & 833.7 \\
\bottomrule
\end{tabular}}
\end{table}

Two decisive mechanisms emerge from Table~\ref{tab:pathstar_concise}:
\begin{enumerate}[leftmargin=1.5em,itemsep=2pt]
    \item \textbf{Optimization votes for single-track collapse:} When \texttt{static\_multi\_slot\_v3} eventually improved OOD-Width EM from $3.28\%$ (Phase-1) to $21.72\%$, representation probes revealed that all 4 slots had collapsed to identical representations (inter-slot cosine similarity $1.000$ across every loop step, causal slot-masking switch rate $0.10\%$). Similarly, when a learned width gate was regularized cleanly in \texttt{dwlb\_v4}, its accuracy rose to $37.42\%$ specifically because the gate learned to close all auxiliary slots ($\Keff = 1.00$, $0.00\%$ causal switch).
    \item \textbf{Training-time gates suffer early-exit overfitting and mask overhead:} A dynamic-depth baseline (\texttt{dynamic\_depth\_looped}, Appendix~\ref{app:pathstar}) learned $\Teff=1.17$ on ID ($98.12\%$ EM) only to collapse to $16.54\%$ OOD-Width, and multiplying tensors by zero masks never reduced real GPU latency ($833.7\,\mathrm{ms}$ vs.\ $171.6\,\mathrm{ms}$).
\end{enumerate}

This negative result establishes a crisp boundary condition: \textbf{tasks solvable by monotonic backward lookup do not benefit from parallel latent hypotheses}. Multi-slot state parallelism is warranted only when local ambiguities couple non-monotonically across constraints---where no single backward path exists without exploring mutually exclusive assignments and propagating their consequences to contradiction. We therefore turn to bidirectional constraint satisfaction problems (CSPs) as the natural testbed for latent width scaling.

\section{Dynamic-Width Looped Block (DWLB)}
\label{sec:method}

Let an input CSP instance be encoded as a sequence of $L$ tokens (81 board cells for Sudoku, 40 vertices for Graph 4-Coloring, or $2n+m=100$ literal and clause nodes for 3-SAT) with input embeddings $x \in \R^{B \times L \times D}$ and a binary decision mask $m_{\mathrm{dec}} \in \{0,1\}^{B \times L}$ indicating undecided variables (blanks or decision literals). Let $f_\theta: \R^{\cdot \times L \times D} \to \R^{\cdot \times L \times D}$ denote a bidirectional Transformer block stack consisting of $n_{\mathrm{loop}} = 2$ Pre-RMSNorm layers with multi-head self-attention (either dense or edge-biased by structural adjacency) and a $4D$-width GELU MLP.

\subsection{Shared Recurrent Core and Decision-Only Orthogonal Splitting}
Following looped Transformer conventions~\citep{geiping2025scaling,zhu2025ouro}, we preserve persistent anchoring to the input puzzle by injecting a learned projection $x_{\mathrm{inj}} = W_{\mathrm{inj}} x$ at every recurrent iteration:
\begin{equation}
    h^{(t+1)} = f_\theta\bigl(h^{(t)} + x_{\mathrm{inj}}\bigr), \qquad h^{(0)} = x.
    \label{eq:single_track_step}
\end{equation}
After running $\tprobe$ shared single-track iterations (we use $\tprobe = 2$ throughout DWLB, and $\tprobe = 1$ for static $K$-slot baselines), an instance routed to the wide $K$-slot regime ($K=4$) is expanded into a spatially isolated slot tensor $H^{(t_{\mathrm{split}})} \in \R^{B_w \times K \times L \times D}$:
\begin{equation}
    H^{(t_{\mathrm{split}})}_{b,k,\ell,:} = h^{(t_{\mathrm{split}})}_{b,\ell,:} + m_{\mathrm{dec},b,\ell} \cdot p_\ell \cdot \tilde{e}_k,
    \label{eq:slot_split}
\end{equation}
where slot $k=0$ acts as an unperturbed anchor ($\tilde{e}_0 = \mathbf{0}$), and slots $k \in \{1,\dots,K-1\}$ receive $L_2$-normalized learnable embeddings initialized as mutually orthogonal vectors and scaled by $s_{\mathrm{slot}}=0.5$:
\begin{equation}
    \tilde{e}_k = s_{\mathrm{slot}} \frac{e_k}{\|e_k\|_2}, \qquad k \in \{1,\dots,K-1\}.
\end{equation}
Two structural details in Eq.~\eqref{eq:slot_split} are critical:
(1) \emph{Clue / clause anchoring}: multiplying by $m_{\mathrm{dec},b,\ell}$ prevents slot symmetry-breaking perturbations from corrupting fixed puzzle clues or clause nodes.
(2) \emph{Polarity-equivariant splitting for Boolean literals}: on bipartite SAT graphs where variable $v$ is represented by dual literal nodes $(2v, 2v+1)$ for $(\neg v, v)$, setting $p_{2v} = -1$ and $p_{2v+1} = +1$ (and $p_\ell = 1$ elsewhere) guarantees exact polarity equivariance under variable flipping.

\subsection{CrossSlotWorkspace and Layout-Native \texttt{einsum} Acceleration}
To let parallel hypotheses exchange partial deductions or falsify inconsistent branches without collapsing into one vector, each wide step applies a lightweight cross-slot attention layer (\texttt{CrossSlotWorkspace}) across the $K$ slots \emph{at every token position} $\ell \in \{1,\dots,L\}$ independently:
\begin{equation}
    H^{(t)} \leftarrow H_{\mathrm{intra}}^{(t)} + \gamma_{\mathrm{ws}} \cdot \operatorname{Attn}_K\bigl(\operatorname{RMSNorm}(H_{\mathrm{intra}}^{(t)})\bigr),
    \label{eq:cross_slot}
\end{equation}
where $H_{\mathrm{intra}}^{(t)} = f_\theta\bigl(H^{(t-1)} + x_{\mathrm{inj}}\bigr)$ applies $f_\theta$ identically across the flattened batch-slot dimension $B_w K$, $\operatorname{Attn}_K$ projects to a bottleneck workspace width $d_{\mathrm{ws}} = d_{\mathrm{model}}/2 = 128$ across $4$ heads, and the scalar gate $\gamma_{\mathrm{ws}}$ is initialized to $0$ so slots start decoupled and smoothly learn communication bandwidth.

\paragraph{Systems Bottleneck Diagnosis and Resolution.}
A naive implementation stores $H$ in $[B, L, K, D]$ and invokes PyTorch's \texttt{scaled\_dot\_product\_attention} (SDPA) over the length-$K=4$ axis after reshaping $B \cdot L$ queries (e.g., $256 \times 81 = 20{,}736$ sequences of length $4$). As verified in Section~\ref{sec:systems}, SDPA dispatches CUTLASS memory-efficient kernels padded to $64\times 64$ tiles, spending $18.10\,\mathrm{ms}$ on tiny $4\times 4$ interactions---$5.6\times$ slower than all 24 intra-slot FlashAttention layers combined ($3.21\,\mathrm{ms}$). We resolve this completely by keeping the recurrent loop in $[B, K, L, D]$ layout (eliminating two $B\times L\times K\times D$ transposes per step) and replacing SDPA with layout-native \texttt{einsum}:
\begin{equation}
    S_{b,\ell,h,k,j} = \frac{1}{\sqrt{d_h}} \sum_{d=1}^{d_h} Q_{b,k,\ell,h,d} K_{b,j,\ell,h,d}, \qquad
    Y_{b,k,\ell,h,d} = \sum_{j=1}^{K} \softmax_j(S)_{b,\ell,h,k,j}\, V_{b,j,\ell,h,d},
\end{equation}
which compiles cleanly via \texttt{torch.compile} into 22 compact \texttt{aten::bmm} calls and achieves $2.38\times 10^{-7}$ maximum fp32 numerical discrepancy relative to SDPA.

\subsection{Local Sparsemax Collapse and Repulsion-Free WTA Training}
\label{sec:collapse_wta}
At loop termination $t = T$, we avoid linear averaging across mutually incompatible hypotheses---since the average of two valid discrete assignments is typically invalid---by projecting slot states onto the probability simplex via \textbf{Sparsemax}~\citep{martins2016sparsemax} at each decision position $\ell$:
\begin{equation}
    s_{b,\ell,k} = w_{\mathrm{cell}}^\top \tilde{H}_{b,\ell,k,:} + w_{\mathrm{brd}}^\top \Bigl(\frac{1}{L}\sum_{\ell'=1}^{L} \tilde{H}_{b,\ell',k,:}\Bigr), \qquad
    \alpha_{b,\ell,:} = \sparsemax(s_{b,\ell,:}),
    \label{eq:sparsemax_collapse}
\end{equation}
where $\tilde{H} = \operatorname{RMSNorm}_{\mathrm{col}}(H^{(T)})$ combines a local variable/cell score with a global board score, and the collapsed hidden state is $h^{\mathrm{out}}_{b,\ell,:} = \sum_{k=0}^{K-1} \alpha_{b,\ell,k} H^{(T)}_{b,\ell,k,:}$. For 3-SAT's paired literal formulation, scores are averaged across each variable's literal pair $(2v, 2v+1)$ so Sparsemax selects slots consistently per Boolean variable. Logits are then read out via $z_{b,\ell} = W_{\mathrm{lm}} \operatorname{RMSNorm}(h^{\mathrm{out}}_{b,\ell,:})$.

To prevent auxiliary slots from dying while avoiding artificial feature separation, we initially hypothesized combining Cross-Entropy ($\mathcal{L}_{\mathrm{CE}}$), soft Winner-Take-All ($\mathcal{L}_{\mathrm{WTA}}$, \citealt{rupprecht2017learning}), and an explicit cosine repulsion hinge loss ($\mathcal{L}_{\mathrm{rep}}$). However, our P1 ablation (Section~\ref{sec:ablations}) proves that \textbf{explicit repulsion harms accuracy}: removing it ($\lambda_{\mathrm{rep}} = 0$) boosts EM by $+2.20\text{ pp}$ while eliminating two hyperparameters. Our simplified multi-slot training objective is therefore simply:
\begin{equation}
    \mathcal{L}_{\mathrm{slot}} = \mathcal{L}_{\mathrm{CE}}(z, y) + \lambda_{\mathrm{wta}} \mathcal{L}_{\mathrm{WTA}}(z^{\mathrm{slots}}, y),
    \label{eq:wta_obj}
\end{equation}
where $z^{\mathrm{slots}}_{b,\ell,k} = W_{\mathrm{lm}} \operatorname{RMSNorm}(H^{(T)}_{b,\ell,k,:})$ reads out each slot individually, $\ell_{\mathrm{ce}}(b,k)$ averages cross-entropy over decision positions $m_{\mathrm{dec}}$, and soft-WTA backpropagates gradient primarily to the best slot for each instance while keeping a small fraction $\epsilon = 0.20$ for runner-up slots:
\begin{equation}
    \mathcal{L}_{\mathrm{WTA}} = \frac{1}{B} \sum_{b=1}^{B} \Bigl[ (1 - \epsilon) \min_{k} \ell_{\mathrm{ce}}(b,k) + \frac{\epsilon}{K} \sum_{k=0}^{K-1} \ell_{\mathrm{ce}}(b,k) \Bigr].
\end{equation}

\subsection{Zero-Parameter Early-Entropy Routing and Dual-Path Optimization}
\label{sec:dwlb_routing}

Motivated by the gating collapse and mask-overhead pitfalls in \textsc{PathStar} (Section~\ref{sec:motivation}), \textbf{DWLB discards learned width gates altogether}. After executing $\tprobe = 2$ shared steps of Eq.~\eqref{eq:single_track_step}, we compute the normalized Shannon entropy of the probe prediction averaged over undecided tokens:
\begin{equation}
    \Hprobe(x) = \frac{1}{\sum_{\ell} m_{\mathrm{dec},\ell}} \sum_{\ell} m_{\mathrm{dec},\ell} \left( -\frac{1}{\log C} \sum_{c=1}^{C} p^{(2)}_{\ell,c} \log p^{(2)}_{\ell,c} \right) \in [0, 1],
    \label{eq:probe_entropy}
\end{equation}
where $p^{(2)}_\ell = \softmax\bigl(W_{\mathrm{lm}} \operatorname{RMSNorm}(h^{(2)}_\ell)\bigr)$ and $C$ is the class cardinality ($9$ for Sudoku, $4$ for GCol, $2$ for 3-SAT). This routing signal uses \textbf{zero extra parameters}.

\paragraph{Unbiased Dual-Path Training.}
To ensure both fast ($K{=}1$) and wide ($K{=}4$) tails perform accurately without competing for a brittle threshold during training, every training batch optimizes both paths simultaneously:
\begin{equation}
    \mathcal{L}_{\mathrm{DWLB}} = \mathcal{L}_{\mathrm{CE}}^{(K=4)} + \lambda_{\mathrm{wta}} \mathcal{L}_{\mathrm{WTA}} + \lambda_{k1} \mathcal{L}_{\mathrm{CE}}^{(K=1)} + \lambda_{\mathrm{probe}} \mathcal{L}_{\mathrm{CE}}^{(\mathrm{probe})},
    \label{eq:dwlb_loss}
\end{equation}
with $\lambda_{\mathrm{wta}}=0.20$, $\lambda_{k1}=0.25$, and $\lambda_{\mathrm{probe}}=0.10$. Notably, jointly supervising the single-track tail acts as a multi-task regularizer on the shared core $f_\theta$, improving full-width accuracy ($\tau{=}0$) slightly over pure static multi-slot training in all three CSP domains (Table~\ref{tab:main_csp}).

\paragraph{Dynamic Batch Partitioning at Inference.}
At test time, given a single scalar threshold $\tau \in [0,1]$, DWLB physically slices the batch into disjoint subsets $\mathcal{I}_{\mathrm{fast}} = \{b : \Hprobe(x_b) \le \tau\}$ and $\mathcal{I}_{\mathrm{wide}} = \{b : \Hprobe(x_b) > \tau\}$ (Algorithm~\ref{alg:dwlb_infer}). Only $\mathcal{I}_{\mathrm{wide}}$ tensors are expanded to $[B_w, K, L, D]$ and evaluated through \texttt{CrossSlotWorkspace} and Sparsemax collapse, ensuring FLOP reductions translate directly into GPU wall-clock speedups under \texttt{torch.compile(..., dynamic=True)}.

\begin{algorithm}[t]
\caption{DWLB Zero-Parameter Sample-Level Inference}
\label{alg:dwlb_infer}
\begin{algorithmic}[1]
\REQUIRE Input $x$, decision mask $m_{\mathrm{dec}}$, total steps $T$, probe step $\tprobe=2$, threshold $\tau$.
\STATE Compute $x_{\mathrm{inj}} = W_{\mathrm{inj}} x$; initialize $h \leftarrow x$.
\FOR{$t = 1$ \TO $\tprobe$}
    \STATE $h \leftarrow f_\theta(h + x_{\mathrm{inj}})$ \hfill\COMMENT{Shared single-track prefix}
\ENDFOR
\STATE $z_{\mathrm{probe}} \leftarrow W_{\mathrm{lm}} \operatorname{RMSNorm}(h)$; compute $\Hprobe(x)$ via Eq.~\eqref{eq:probe_entropy}.
\STATE Partition indices: $\mathcal{I}_{\mathrm{fast}} \leftarrow \{b : \Hprobe(x_b) \le \tau\}$, \; $\mathcal{I}_{\mathrm{wide}} \leftarrow \{b : \Hprobe(x_b) > \tau\}$.
\IF{$\mathcal{I}_{\mathrm{fast}} \neq \emptyset$}
    \STATE Run $T - \tprobe$ single-track loops on $h[\mathcal{I}_{\mathrm{fast}}]$; read out $z[\mathcal{I}_{\mathrm{fast}}]$. \hfill\COMMENT{Fast $K{=}1$ path}
\ENDIF
\IF{$\mathcal{I}_{\mathrm{wide}} \neq \emptyset$}
    \STATE Split $H \leftarrow h[\mathcal{I}_{\mathrm{wide}}] + m_{\mathrm{dec}}[\mathcal{I}_{\mathrm{wide}}] \odot (p \cdot \tilde{e}_k)$ in $[B_w, K, L, D]$. \hfill\COMMENT{Eq.~\eqref{eq:slot_split}}
    \FOR{$t = \tprobe + 1$ \TO $T$}
        \STATE $H \leftarrow \operatorname{CrossSlot}_{\mathrm{einsum}}\bigl(f_\theta(H + x_{\mathrm{inj}}[\mathcal{I}_{\mathrm{wide}}])\bigr)$ \hfill\COMMENT{Layout-native $K{=}4$ loop}
    \ENDFOR
    \STATE Collapse $\alpha \leftarrow \sparsemax(s_{\mathrm{cell}} + s_{\mathrm{brd}})$; read out $z[\mathcal{I}_{\mathrm{wide}}]$ from $\sum_k \alpha_k H_k$.
\ENDIF
\RETURN Combined logits $z$.
\end{algorithmic}
\end{algorithm}

\section{Experimental Setup}
\label{sec:setup}

To rule out domain-specific 2D grid overfitting and test architectural generality rigorously, we evaluate DWLB across three non-monotonic CSP benchmarks with decreasing structural priors, all strictly verified for zero train/test overlap:

\begin{enumerate}[leftmargin=1.5em,itemsep=3pt]
    \item \textbf{Sudoku-Extreme (2D Constraint Grid):} Derived from \texttt{sapientinc/sudoku-extreme}~\citep{wang2025hrm}, comprising $200{,}000$ training puzzles and $8{,}000$ test puzzles stratified evenly ($2{,}000$ each) by official search rating: \emph{Easy} ($r=0$), \emph{Medium} ($1 \le r \le 5$), \emph{Hard} ($6 \le r \le 20$), and \emph{Extreme} ($r > 20$). Each 81-cell token embeds digit (\texttt{0}=blank, \texttt{1..9}=clue) summed with learned row, column, $3\times 3$ box, and cell embeddings. Attention is full bidirectional MHSA.
    \item \textbf{Irregular Graph 4-Coloring (\textsc{GCol-40}, Zero Grid Prior):} To strip away Sudoku's fixed $9\times 9$ grid prior, we build an OpenMP C++17 generator sampling Erd\H{o}s--R\'enyi graphs ($N=40$ nodes, edge density $p \in [0.19, 0.24]$) with randomized vertex permutations, greedily carving minimal clue sets ($16\text{--}28$ blanks per graph) verified by an exact MRV backtracking solver to admit a \emph{unique} valid 4-coloring. A random-fill baseline solves $<5\%$ of instances. We generate $100{,}000$ training and $4{,}000$ difficulty-stratified test graphs ($1{,}000$ per bucket by MRV backtracks). Tokens encode clue color + node ID + vertex degree, using edge-biased attention over $3$ relation types (non-edge, graph edge, self-loop).
    \item \textbf{Unbiased Phase-Transition Random 3-SAT (\textsc{3-SAT-16}, Zero Clues):} At $n=16$ variables and $m=68$ distinct random clauses (clause-to-variable ratio $m/n = 4.25$, right at the hard satisfiability phase transition), formulas are filtered strictly for a \emph{unique} satisfying assignment with \emph{zero initial variable clues} and zero planted majority bias (majority-sign heuristic solves $<5\%$). Following NeuroSAT~\citep{selsam2019neurosat}, we represent each formula as a literal--clause bipartite graph of length $L = 2n + m = 100$ nodes, preserving exact permutation and variable-polarity equivariance (verified numerically to $<10^{-5}$ logit discrepancy under variable flips). Importantly, we enforce a \textbf{strict sparse attention mask} (\texttt{edge\_type == 0 $\to -10^4$}) across non-edges; a diagnostic ablation without hard masking leaked $97\%$ softmax mass to non-edges at $L=100$, causing total failure ($0.00\%$ solved), whereas hard sparse masking restores clean message passing ($72.92\%$ single-track, $93.50\%$ DWLB). Dataset split: $100{,}000$ train / $4{,}000$ stratified test by DPLL backtracks (with pure-literal rule disabled to measure true branching complexity).
\end{enumerate}

\paragraph{Iso-Param and Iso-FLOPs Controls.}
All models use $d_{\mathrm{model}}=256$, $n_{\mathrm{heads}}=4$, $n_{\mathrm{loop}}=2$ Pre-RMSNorm layers, \texttt{bfloat16} precision, AdamW ($\mathrm{lr}=5\times 10^{-4}$ cosine to $5\times 10^{-5}$, weight decay $0.1$, batch size $256$; $15\mathrm{k}$ steps on Sudoku, $10\mathrm{k}$ steps on GCol and 3-SAT, $\mathrm{seed}=42$). Alongside the base single-track model (\texttt{Fixed T=12}, $\sim 1.67\mathrm{M}$ params, $1\times$ FLOPs), we run two critical $4\times$-FLOPs controls matching $K{=}4, T{=}12$ compute:
(i) \textbf{Longitudinal depth} \texttt{Fixed T=48} ($4\times$ recurrent steps, identical $1.67\mathrm{M}$ params), and
(ii) \textbf{Transverse width} \texttt{Fixed d=512} on Sudoku ($T=12$, $6.62\mathrm{M}$ params---$3.67\times$ larger than DWLB).

\paragraph{Evaluation and Pure-Inference Latency Protocol.}
We report exact full-board/full-assignment solve rate (\emph{Overall EM} or \emph{Solved \%}; verifying $0$ clue mismatches, $0$ constraint violations, and exact solution uniqueness checks) alongside decision-token accuracy (\emph{Blank Acc} / \emph{Dec Acc}). All GFLOPs count true forward multiply-adds per instance, and pure-inference wall-clock latencies (\texttt{ms / 256 batch}) are measured on an idle NVIDIA RTX PRO 5000 (72 GB) over shuffled mixed-difficulty test streams in \texttt{bfloat16} with \texttt{torch.compile(..., dynamic=True)}, warm-up iterations, and CUDA event synchronization.

\section{Results and Mechanistic Analysis}
\label{sec:results}

\subsection{Iso-FLOPs Comparison and the Longitudinal Depth Collapse Law}

\begin{table}[t]
\centering
\caption{\textbf{Main Iso-FLOPs \& Cross-Task Results across 3 Non-Monotonic CSP Benchmarks.} Test stream inference uses \texttt{torch.compile} (\texttt{bfloat16}, \texttt{ms/256 batch}) on RTX PRO 5000. On irregular topologies (\textsc{GCol-40} and \textsc{3-SAT-16}), quadrupling single-track depth ($T{=}12 \to 48$) causes severe \emph{depth collapse} ($-14.30\text{ pp}$ and $-10.77\text{ pp}$), whereas latent width ($K{=}4$ and DWLB) breaks the single-track ceiling on every task.}
\label{tab:main_csp}
\resizebox{\textwidth}{!}{%
\setlength{\tabcolsep}{4pt}
\begin{tabular}{llrrrrrrrrrr}
\toprule
\textbf{Task} & \textbf{Model} & \textbf{Params} & \textbf{GFLOPs} & \textbf{ms/256} & \textbf{Overall} & \textbf{Easy} & \textbf{Med.} & \textbf{Hard} & \textbf{Ext.} & \textbf{Dec/Blk} \\
\midrule
\multirow{7}{*}{Sudoku} & \texttt{Fixed T=12} ($K{=}1$) & 1.67M & 3.23 & 7.7 & 44.04\% & 87.45 & 34.55 & 24.20 & 29.85 & 79.51\% \\
 & \texttt{Fixed d=512} ($T{=}12$) & 6.62M & 12.60 & 23.4 & 47.01\% & 85.35 & 39.95 & 29.25 & 33.35 & 78.41\% \\
 & \texttt{Fixed T=48} ($K{=}1$) & 1.67M & 12.89 & 31.9 & 52.12\% & 91.70 & 53.60 & 28.85 & 34.20 & 77.86\% \\
 & \texttt{Static K=4} (Full) & 1.81M & 13.02 & 95.6$^\dagger$ & 60.32\% & 92.30 & 65.90 & 38.30 & 44.80 & 84.20\% \\
 & \texttt{Static K=4} ($\lambda_{\mathrm{rep}}{=}0$) & 1.81M & 13.02 & 42.5 & 62.59\% & 92.55 & \textbf{71.30} & 39.60 & \textbf{46.85} & \textbf{85.24\%} \\
 & \texttt{DWLB} ($\tau{=}0.47$, $\Keff{=}3.10$) & 1.81M & 9.46 & \textbf{29.8} & 56.88\% & 91.10 & 49.70 & 40.75 & 45.95 & 83.46\% \\
 & \texttt{DWLB} ($\tau{=}0.30$, $\Keff{=}3.86$) & 1.81M & 11.73 & 39.3 & \textbf{62.91\%} & \textbf{94.60} & 69.80 & \textbf{41.15} & 46.10 & 85.03\% \\
\midrule
\multirow{5}{*}{GCol-40} & \texttt{Fixed T=12} ($K{=}1$) & 1.66M & 1.55 & 4.6 & 92.85\% & 99.60 & 97.60 & 92.00 & 82.40 & 98.13\% \\
 & \texttt{Fixed T=48} ($K{=}1$) & 1.66M & 6.20 & 18.3 & 78.55\% & 96.70 & 83.80 & 75.90 & 57.50 & 93.89\% \\
 & \texttt{Static K=4} ($\lambda_{\mathrm{rep}}{=}0$) & 1.80M & 6.28 & 20.6 & 96.33\% & \textbf{100.00} & 98.90 & 96.40 & 89.90 & 99.07\% \\
 & \texttt{DWLB} ($\tau{=}0.40$, $\Keff{=}1.69$) & 1.80M & 2.54 & \textbf{8.4} & 96.30\% & 99.50 & 98.60 & 95.00 & 92.10 & 99.05\% \\
 & \texttt{DWLB} ($\tau{=}0$, $\Keff{=}4.00$) & 1.80M & 5.85 & 19.7 & \textbf{98.55\%} & \textbf{100.00} & \textbf{99.90} & \textbf{99.10} & \textbf{95.20} & \textbf{99.58\%} \\
\midrule
\multirow{4}{*}{3-SAT-16} & \texttt{Fixed T=12} ($K{=}1$) & 1.66M & 4.03 & 13.8 & 72.92\% & 70.30 & 76.60 & 72.60 & 71.80 & 91.38\% \\
 & \texttt{Fixed T=48} ($K{=}1$) & 1.66M & 16.10 & 56.8 & 62.15\% & 58.90 & 67.30 & 62.90 & 60.90 & 85.39\% \\
 & \texttt{Static K=4} ($\lambda_{\mathrm{rep}}{=}0$) & 1.79M & 16.25 & 62.0 & 92.45\% & 93.00 & 93.30 & 92.50 & 91.10 & 97.79\% \\
 & \texttt{DWLB} ($\tau{=}0$, $\Keff{=}4.00$) & 1.79M & 15.14 & 58.5 & \textbf{93.50\%} & \textbf{94.50} & \textbf{94.10} & \textbf{93.30} & \textbf{92.10} & \textbf{98.25\%} \\
\bottomrule
\multicolumn{11}{l}{\footnotesize $^\dagger$ Unoptimized eager SDPA latency before Stage 2A \texttt{einsum} refactoring; compiled mixed-stream benchmarks were run post-Stage 2A.}
\end{tabular}}
\end{table}

Table~\ref{tab:main_csp} and Figure~\ref{fig:law_routing}a present the unified cross-task evaluation under matched compute and parameter budgets. Three systematic phenomena stand out:

\paragraph{1. State parallelism dominates both transverse widening and longitudinal deepening.}
On \textsc{Sudoku-Extreme} under an $\sim 13\text{ GFLOPs/board}$ budget, widening single-track $d_{\mathrm{model}}$ to $512$ ($6.62\mathrm{M}$ params, $3.67\times$ larger than DWLB) reaches only $47.01\%$ EM and actually \emph{degrades} \emph{Easy} accuracy from $87.45\%$ to $85.35\%$, indicating memorization/overfitting without resolving constraint interference. Deepening the single-track loop to $T=48$ reaches $52.12\%$ EM, yet its per-blank token accuracy drops from $79.51\%$ to $77.86\%$ ($79.63\% \to 78.00\%$ in P0 eval), revealing snowballing global corruption when a single stream iterates too long on an unverified guess. By contrast, \texttt{DWLB ($\tau{=}0.30$)} reaches $\mathbf{62.91\%}$ ($+10.79\text{ pp}$ over $T{=}48$, $+15.90\text{ pp}$ over $d{=}512$) while lifting blank accuracy to $85.03\%$ ($85.24\text{--}85.34\%$ for \texttt{Static K=4, $\lambda_{\mathrm{rep}}{=}0$}).

\paragraph{2. The Longitudinal Depth Collapse Law on irregular topologies.}
Whereas Sudoku's regular 2D structure still permits modest board-EM gains from $T=12$ to $T=48$, stripping away the 2D grid prior reveals a striking inversion: on irregular \textsc{GCol-40}, deepening $T=12 \to 48$ causes solve rate to \emph{collapse} by $\mathbf{-14.30\text{ pp}}$ ($92.85\% \to 78.55\%$, with \emph{Extreme} plummeting from $82.40\%$ to $57.50\%$); on 0-clue \textsc{3-SAT-16}, $T=48$ collapses by $\mathbf{-10.77\text{ pp}}$ ($72.92\% \to 62.15\%$). Over-smoothing and compounding single-track interference turn longitudinal depth into negative scaling. Expanding latent width ($K=4$) completely reverses this collapse, boosting accuracy to $\mathbf{98.55\%}$ on \textsc{GCol-40} ($+20.00\text{ pp}$ over $T{=}48$) and $\mathbf{93.50\%}$ on \textsc{3-SAT-16} ($+31.35\text{ pp}$ over $T{=}48$, $+20.58\text{ pp}$ over $T{=}12$). Thus, on irregular non-monotonic CSPs, \textbf{latent width is not merely more efficient than longitudinal depth---it breaks an expressivity ceiling that deeper single-track recurrence cannot overcome}.

\paragraph{3. Zero grid-prior generalization.}
Because \textsc{GCol-40} and \textsc{3-SAT-16} share zero 2D board geometry and span arbitrary adjacency graphs and bipartite literal-clause topologies, these gains confirm that multi-slot state isolation and cross-slot workspace attention capture a general algorithmic inductive bias rather than Sudoku-specific symmetry.

\subsection{Single-Factor Ablations and the Occam's Razor Discovery}
\label{sec:ablations}

\begin{table}[t]
\centering
\caption{\textbf{P1 Single-Factor Ablations on Sudoku-Extreme (8,000 Stratified Test Puzzles, Eager Eval).} Removing explicit repulsion (\texttt{no\_rep}) simplifies the loss to $\mathcal{L}_{\mathrm{CE}} + \lambda_{\mathrm{wta}}\mathcal{L}_{\mathrm{WTA}}$ and improves EM by $+2.20\text{ pp}$ ($62.52\%$). Every remaining component (WTA, Sparsemax, and \texttt{CrossSlotWorkspace}) is essential.}
\label{tab:ablations}
\resizebox{\textwidth}{!}{%
\setlength{\tabcolsep}{4pt}
\begin{tabular}{lrrrrrrrrr}
\toprule
\textbf{Variant} & \textbf{Params} & \textbf{Overall EM} & $\Delta$ \textbf{EM} & \textbf{Easy} & \textbf{Med.} & \textbf{Hard} & \textbf{Ext.} & \textbf{Blank Acc} & \textbf{Extreme Per-Slot EM [0..3]} \\
\midrule
\texttt{Full} ($\lambda_{\mathrm{rep}}{=}0.05$) & 1.81M & 60.32\% & --- & 92.30 & 65.90 & 38.30 & 44.80 & 84.20\% & [34.05, 36.60, 31.25, 36.70] \\
\texttt{no\_ws} (No CrossSlot) & 1.67M & 58.79\% & $-1.53$ & 91.80 & 62.80 & 37.90 & 42.65 & 83.89\% & [26.15, 24.85, 23.60, \textbf{2.65}] \\
\texttt{softmax} (Linear Mix) & 1.81M & 55.67\% & $-4.65$ & 91.10 & 57.35 & 34.05 & 40.20 & 83.05\% & [26.60, 25.50, 32.30, 26.20] \\
\texttt{no\_wta} ($\lambda_{\mathrm{wta}}{=}0$) & 1.81M & 41.58\% & $-18.74$ & 80.65 & 30.45 & 25.25 & 29.95 & 79.15\% & [30.00, \textbf{0.00}, \textbf{0.00}, \textbf{0.00}] \\
\textbf{\texttt{no\_rep} ($\lambda_{\mathrm{rep}}{=}0$)} & 1.81M & \textbf{62.52\%} & $\mathbf{+2.20}$ & \textbf{92.45} & \textbf{71.30} & \textbf{39.60} & \textbf{46.75} & \textbf{85.34\%} & [22.35, 21.75, 11.75, 22.25] \\
\bottomrule
\end{tabular}}
\end{table}

Table~\ref{tab:ablations} dissects each architectural and training ingredient on \textsc{Sudoku-Extreme}:
\begin{itemize}[leftmargin=1.5em,itemsep=2pt]
    \item \textbf{WTA is the survival backbone (\texttt{no\_wta}: $-18.74\text{ pp}$):} Without winner-take-all competition, slot $0$ captures $84.0\%$ of blank Sparsemax weight while slots $1\text{--}3$ collapse to $0.00\%$ standalone solve rate, degenerating the network below the single-track $T=12$ baseline ($41.58\%$ vs.\ $44.01\%$).
    \item \textbf{Sparsemax prevents hypothesis blending (\texttt{softmax}: $-4.65\text{ pp}$):} Replacing simplex-vertex Sparsemax with dense Softmax drops \emph{Medium} EM by $8.55\text{ pp}$ and overall EM by $4.65\text{ pp}$, confirming that linearly averaging mutually exclusive discrete hypotheses reintroduces superposition interference.
    \item \textbf{CrossSlotWorkspace balances specialization (\texttt{no\_ws}: $-1.53\text{ pp}$):} Disabling cross-slot communication starves slot 3 ($2.65\%$ Extreme EM) and forfeits $1.53\text{ pp}$ ($3.73\text{ pp}$ vs.\ \texttt{no\_rep}), showing that slots require low-bandwidth consensus exchange to cross-check conflicts.
    \item \textbf{Removing explicit repulsion (\texttt{no\_rep}: $+2.20\text{ pp}$):} Contrary to standard diversity-regularized multi-branch wisdom, setting $\lambda_{\mathrm{rep}} = 0$ \emph{improves} overall EM to $62.52\%$ ($71.30\%$ on \emph{Medium}, $+5.40\text{ pp}$ over \texttt{Full}) while simplifying the objective and removing two hyperparameters ($\lambda_{\mathrm{rep}}, \delta$).
\end{itemize}

\subsection{Mechanistic Probes: Spontaneous Phase Transition and Local Assembly}
\label{sec:mechanisms}

\begin{figure}[t]
    \centering
    \includegraphics[width=\textwidth]{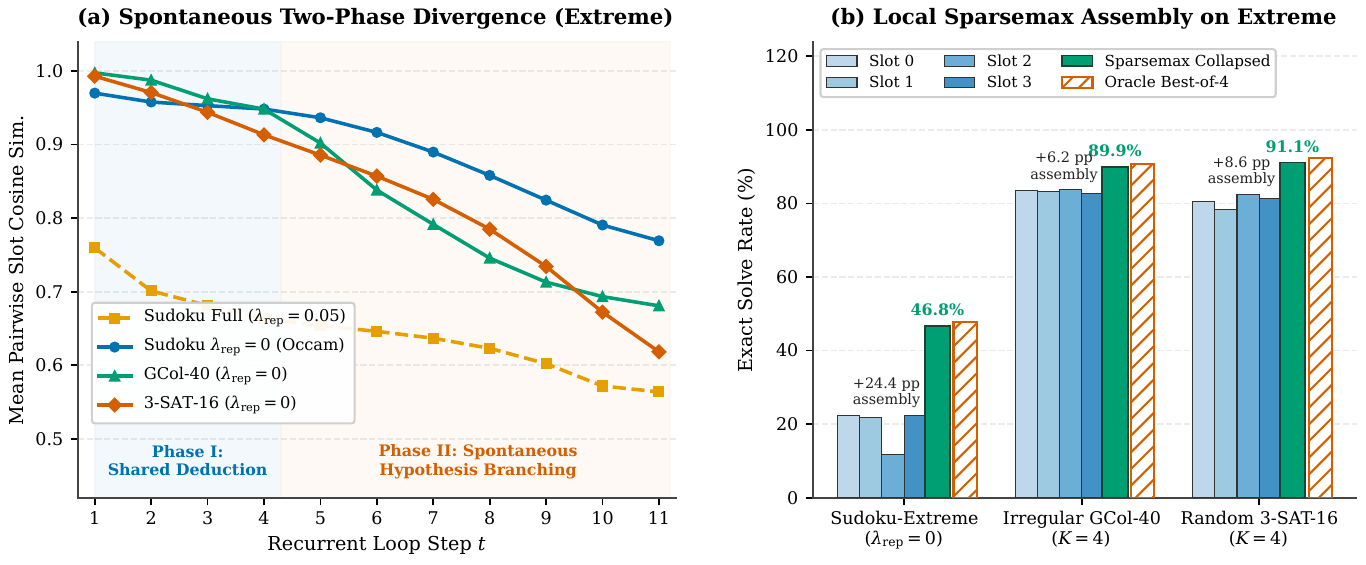}
    \caption{\textbf{Mechanistic Evidence Across All Three CSP Benchmarks (\emph{Extreme} Bucket).} (a) Mean pairwise slot cosine similarity across loop steps $t=1\dots 11$: without repulsion ($\lambda_{\mathrm{rep}}=0$), all three domains spontaneously exhibit Phase I consensus deduction ($\cos > 0.91$) followed by Phase II smooth divergence ($\cos \to 0.62\text{--}0.77$). (b) On \emph{Extreme} instances, Sparsemax collapsed solve rates exceed the best single slot by $+24.4\text{ pp}$ (Sudoku), $+6.2\text{ pp}$ (GCol), and $+8.6\text{ pp}$ (3-SAT), approaching or matching Oracle Best-of-4.}
    \label{fig:mechanisms}
\end{figure}

Why does dropping explicit repulsion \emph{improve} both accuracy and functional specialization? Inspection of step-wise slot cosine similarity (Figure~\ref{fig:mechanisms}a, Table~\ref{tab:probes}) exposes an emergent \textbf{two-phase cognitive transition}:
with $\lambda_{\mathrm{rep}}=0.05$ (\texttt{Full}), forced repulsion drives slots apart immediately at step $t=1$ ($\cos = 0.760 \to 0.564$), prematurely fracturing shared constraint propagation on easy deterministic deductions. When $\lambda_{\mathrm{rep}}=0$, \textbf{all three CSP tasks spontaneously self-organize the exact same curve}: slots stay tightly coupled through early deduction steps (\textsc{Sudoku}: $0.970 \to 0.948$ at $t=1\text{--}4$; \textsc{GCol-40}: $0.997 \to 0.948$; \textsc{3-SAT-16}: $0.993 \to 0.913$), sharing easy propagation across all tracks before smoothly bifurcating in later steps ($0.769$, $0.681$, $0.618$ at $t=11$) when combinatorial ambiguity demands branching.

Furthermore, Figure~\ref{fig:mechanisms}b and causal intervention probes (Table~\ref{tab:probes}, measuring decision changes when the Sparsemax-winning slot at each undecided token is masked out and inference re-runs) rule out post-hoc puzzle-level ensembling:
\begin{itemize}[leftmargin=1.5em,itemsep=2pt]
    \item On \textsc{Sudoku-Extreme} (\texttt{no\_rep}), individual slots solve only $11.75\%\text{--}22.35\%$ of \emph{Extreme} boards independently, yet cell-level Sparsemax assembly doubles this to $\mathbf{46.75\%}$ ($+24.40\text{ pp}$ over the best single slot, nearly matching the Oracle Best-of-4 bound of $47.65\%$ on \emph{Extreme} and $63.36\%$ overall). Masking the winning slot flips $15.97\%$ of blank decisions while preserving $\mathbf{100.00\%}$ of given clue constraints.
    \item On \textsc{GCol-40} and \textsc{3-SAT-16}, \emph{Extreme} Sparsemax assembly similarly jumps $+6.20\text{ pp}$ ($83.7\% \to 89.90\%$) and $+8.60\text{ pp}$ ($82.5\% \to 91.10\%$) above the strongest individual slot, establishing true \emph{local constraint stitching} across parallel tracks.
\end{itemize}

\begin{table}[t]
\centering
\caption{\textbf{Mechanistic \& Causal Probes (\emph{Extreme}, 1,000 instances per task).} All three $\lambda_{\mathrm{rep}}=0$ models exhibit spontaneous early consensus ($\cos(t=1)$) followed by late divergence ($\cos(t=11)$), balanced cross-slot attention weights ($\alpha_{\mathrm{mean}}$), and huge local assembly gaps over standalone slots.}
\label{tab:probes}
\resizebox{\textwidth}{!}{%
\begin{tabular}{lcccccc}
\toprule
\textbf{Model ($\lambda_{\mathrm{rep}}{=}0$)} & $\gamma_{\mathrm{ws}}$ & $\cos(t{=}1 \to 11)$ & \textbf{Best Slot} & \textbf{Collapsed} & \textbf{Oracle Bo4} & \textbf{Causal Flip} \\
\midrule
Sudoku (\texttt{no\_rep}) & $+0.0801$ & $0.970 \to 0.769$ & 22.35\% & \textbf{46.75\%} & 47.65\% & 15.97\% (100.0\% clue) \\
GCol-40 (\texttt{multi\_slot}) & $-0.1381$ & $0.997 \to 0.681$ & 83.70\% & \textbf{89.90\%} & 90.60\% & 1.51\% \\
3-SAT-16 (\texttt{multi\_slot}) & $-0.0669$ & $0.993 \to 0.618$ & 82.50\% & \textbf{91.10\%} & 92.30\% & 4.08\% \\
\bottomrule
\end{tabular}}
\end{table}

\subsection{Systems Profiling, GPU Pareto Dominance, and the Zero-Clue Routing Boundary}
\label{sec:systems}

\begin{table}[t]
\centering
\caption{\textbf{Stage 2A PyTorch Profiler Breakdown (\texttt{sudoku\_abl\_no\_rep}, \texttt{batch\_size=256}, \texttt{bfloat16}).} Eliminating length-$4$ SDPA CUTLASS tile padding via layout-native \texttt{einsum} yields an $8.4\times$ attention speedup and $1.46\times$ compiled full-inference acceleration with $2.38\times 10^{-7}$ fp32 equivalence.}
\label{tab:profiler}
\resizebox{\textwidth}{!}{%
\begin{tabular}{lrrr}
\toprule
\textbf{Metric / CUDA Kernel Group} & \textbf{Before (SDPA, $[B,L,K,D]$)} & \textbf{After (\texttt{einsum}, $[B,K,L,D]$)} & \textbf{Speedup} \\
\midrule
CrossSlot Attn (11 steps, compiled) & 18.10 ms (11 SDPA calls) & \textbf{2.15 ms} (22 \texttt{bmm} calls) & \textbf{8.4$\times$} \\
Intra-Slot FlashAttention (24 layers) & 3.21 ms & 3.26 ms & 1.0$\times$ \\
Pure Inference (Eager, 256 boards) & 83.69 ms & \textbf{58.61 ms} & \textbf{1.43$\times$} \\
Pure Inference (Compiled, 256 boards) & 61.67 ms & \textbf{42.31 ms} & \textbf{1.46$\times$} \\
Eval + Loss + Aux (Eager, 256 boards) & 83.90 ms & \textbf{66.80 ms} & \textbf{1.26$\times$} \\
\bottomrule
\end{tabular}}
\end{table}

\begin{figure}[t]
    \centering
    \includegraphics[width=\textwidth]{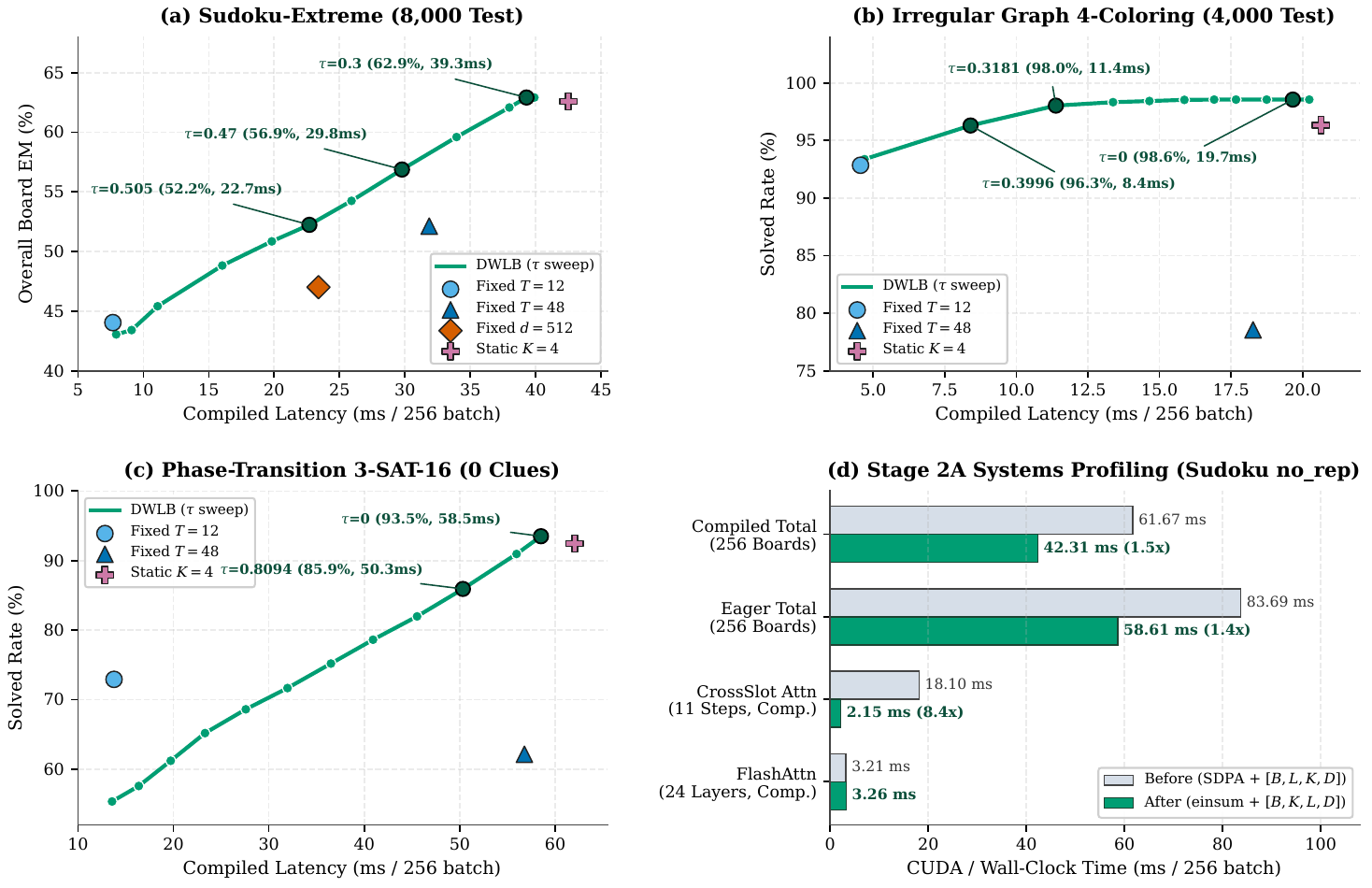}
    \caption{\textbf{Compiled GPU Wall-Clock Pareto Frontiers and Systems Profiling.} (a)--(b) On \textsc{Sudoku-Extreme} and \textsc{GCol-40}, DWLB sweeps dominate both theoretical FLOPs and compiled RTX PRO 5000 latency across all baselines (\texttt{ms / 256} mixed-difficulty stream). (c) On 0-clue \textsc{3-SAT-16}, $\tau{=}0$ reaches $93.50\%$ (beating $T{=}48$ at $58.5\text{ ms}$ vs.\ $56.8\text{ ms}$ and $+31.35\text{ pp}$ higher), while intermediate $\tau$ trades width linearly because 0-clue formulas lack step-2 difficulty separation. (d) Stage 2A profiler optimization removes the $18.10\text{ ms}$ SDPA kernel bottleneck.}
    \label{fig:pareto}
\end{figure}

Table~\ref{tab:profiler} and Figure~\ref{fig:pareto}d document our Stage 2A systems optimization: refactoring \texttt{CrossSlotWorkspace} from $[B,L,K,D]$ SDPA to $[B,K,L,D]$ \texttt{einsum} cuts compiled full-batch inference from $61.67\,\mathrm{ms}$ to $42.31\,\mathrm{ms}$ ($1.46\times$) with identical accuracy ($62.58\%$ EM post-opt, fp32 $\max|\Delta|=2.38\times 10^{-7}$).

\begin{figure}[t]
    \centering
    \includegraphics[width=\textwidth]{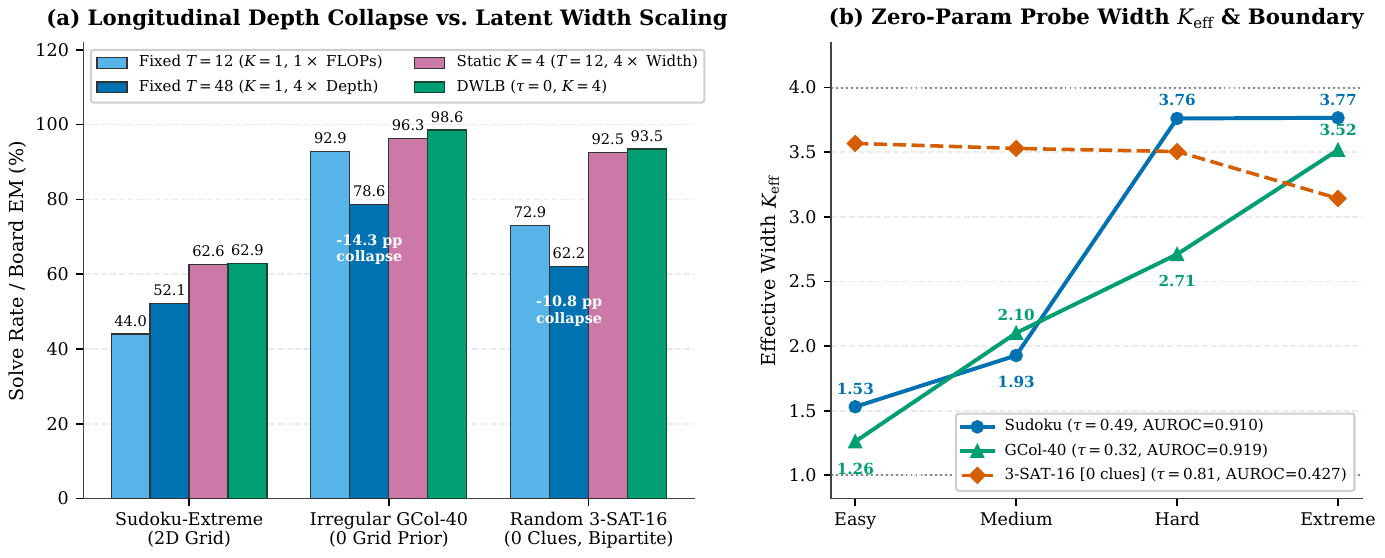}
    \caption{\textbf{The Longitudinal Depth Collapse Law and Adaptive Routing Boundary.} (a) Under matched $4\times$ FLOPs, deepening $T=12 \to 48$ collapses accuracy on \textsc{GCol-40} ($-14.3\text{ pp}$) and \textsc{3-SAT-16} ($-10.8\text{ pp}$), whereas latent width $K{=}4$ advances on all three benchmarks. (b) On clue-anchored tasks (\textsc{Sudoku}, \textsc{GCol}), zero-parameter step-2 entropy allocates width monotonically with instance difficulty ($\text{AUROC}>0.90$), whereas 0-clue \textsc{3-SAT} defines a clear boundary ($\text{AUROC}=0.427$) where shallow entropy lacks signal.}
    \label{fig:law_routing}
\end{figure}

Combining this optimized kernel with zero-parameter step-2 entropy routing (Algorithm~\ref{alg:dwlb_infer}) delivers dual theoretical-FLOPs and wall-clock Pareto dominance on clue-anchored CSPs (Figure~\ref{fig:pareto}a--b, Figure~\ref{fig:law_routing}b):
\begin{itemize}[leftmargin=1.5em,itemsep=2pt]
    \item \textbf{Sudoku-Extreme ($\text{AUROC}=0.9098$):} Step-2 entropy cleanly separates \emph{Easy} (mean $0.404$) from \emph{Hard/Extreme} ($0.533\text{--}0.536$). At $\tau=0.47$ ($\Keff=3.10$: $2.04$ on Easy, $3.97$ on Extreme), DWLB runs in $\mathbf{29.8\,\mathrm{ms}}$---both faster and $26.6\%$ lower FLOPs than \texttt{Fixed T=48} ($31.9\,\mathrm{ms}$)---while winning by $+4.76\text{ pp}$ overall and $\mathbf{+11.75\text{ pp}}$ on \emph{Extreme} ($45.95\%$ vs.\ $34.20\%$). At $\tau=0.505$ ($22.7\,\mathrm{ms}$), it beats \texttt{Fixed d=512} ($23.4\,\mathrm{ms}$) by $+5.23\text{ pp}$; at $\tau=0.30$ ($39.3\,\mathrm{ms}$), it reaches $\mathbf{62.91\%}$, beating static $K{=}4$ ($42.5\,\mathrm{ms}$, $62.59\%$) in both speed and accuracy.
    \item \textbf{GCol-40 ($\text{AUROC}=0.9186$):} Adaptive width scales smoothly from $1.26$ (\emph{Easy}) to $3.52$ (\emph{Extreme}) at $\tau=0.3181$ ($\mathbf{98.02\%}$ solved in $11.4\,\mathrm{ms}$). At $\tau=0.3996$ ($\Keff=1.69$), DWLB achieves $\mathbf{96.30\%}$ in just $\mathbf{8.4\,\mathrm{ms}}$---$\mathbf{2.18\times}$ faster than \texttt{Fixed T=48} ($18.3\,\mathrm{ms}$, $78.55\%$) and $\mathbf{2.45\times}$ faster than \texttt{Static K=4} ($20.6\,\mathrm{ms}$).
    \item \textbf{Honest Boundary on 0-Clue 3-SAT-16 ($\text{AUROC}=0.4272$):} Because random 3-SAT instances at $m/n=4.25$ have \emph{zero initial clues} to trigger local propagation within $\tprobe=2$ steps, step-2 entropy is nearly uniform across difficulty buckets (Figure~\ref{fig:law_routing}b, dashed orange curve). Consequently, DWLB ($\tau=0$) still sets the overall best accuracy at $\mathbf{93.50\%}$, while non-zero $\tau$ degrades smoothly along a near-linear width--accuracy curve (dropping to $55.38\%$ at $\tau=1.0$ vs.\ $72.92\%$ for standalone $T{=}12$, reflecting the multi-task capacity cost of training $K{=}1$ and $K{=}4$ tails without clue-based difficulty separation). Full 12-point sweeps appear in Appendix~\ref{app:sweeps}.
\end{itemize}

\section{Architectural Implications and Outlook for Large Language Models}
\label{sec:llm_outlook}

While our controlled experiments operate on bidirectional CSP encoders at the $\sim 1.8\mathrm{M}$-parameter scale, the structural mechanisms uncovered here---longitudinal depth collapse vs.\ latent width scaling, spontaneous two-phase divergence without repulsion losses, and zero-parameter uncertainty routing---speak directly to core bottlenecks in frontier reasoning LLMs such as OpenAI o1 / DeepSeek-R1~\citep{deepseek2025r1} and recent Looped Language Models~\citep{geiping2025scaling,zhu2025ouro,bae2025mor}. We highlight four concrete architectural implications and an honest systems boundary.

\subsection{Latent Width: The Missing Third Axis of Test-Time Scaling}
Modern inference-time compute scaling relies heavily on either (1) extending explicit Chain-of-Thought token sequences~\citep{wei2022chain,deepseek2025r1}, which forces combinatorial search into a serial 1D natural-language bottleneck (``\emph{Wait, let me double-check...}''), or (2) iterating a single continuous hidden state deeper inside recurrent Transformers such as Coconut~\citep{hao2024coconut}, Huginn~\citep{geiping2025scaling}, Mixture-of-Recursions~\citep{bae2025mor}, and Ouro~\citep{zhu2025ouro}. Our \textsc{GCol-40} and \textsc{3-SAT-16} experiments expose a fundamental limit of the second axis: \textbf{iterating a single residual vector deeper ($T=48$) fails catastrophically on non-monotonic constraint topologies due to over-smoothing and cross-hypothesis interference}.

Expanding \textbf{latent width}---maintaining $K$ spatially isolated continuous state tracks under shared weights and coupling them via lightweight cross-slot attention---provides a third scaling axis orthogonal to both CoT sequence length and loop depth. Crucially, unlike Mixture-of-Experts~\citep{shazeer2017outrageously,fedus2022switch}, which routes tokens to different \emph{parameters} only to immediately sum outputs back into a single hidden state, DWLB parallelizes \emph{states} over the same parameters, preserving disjoint constraint chains until Sparsemax resolves them locally.

\subsection{Spontaneous Divergent Thinking Without Brittle Exploration Regularizers}
A persistent challenge in multi-path latent reasoning and Tree-of-Thoughts search~\citep{yao2023tree} is preventing candidate branches from collapsing without engineering fragile diversity bonuses, orthogonality penalties, or explicit search heuristics. Our P1 and P3 findings offer a simpler recipe for LLM post-training and latent-reasoning pretraining: removing explicit repulsion ($\lambda_{\mathrm{rep}}=0$) consistently outperformed explicit repulsion ($+2.20\text{ pp}$ on Sudoku) while self-organizing into a natural \emph{Phase I shared deduction $\to$ Phase II hypothesis branching} trajectory across every CSP tested. Supplying three clean structural primitives---orthogonal symmetry breaking, low-bandwidth cross-slot communication, and competitive WTA + Sparsemax readout---is sufficient for networks to discover \emph{when} to share knowledge and \emph{when} to fork.

\subsection{Zero-Parameter Uncertainty Routing Over Learned Gate Games}
Adaptive computation in recurrent Transformers and LoopLMs~\citep{graves2016adaptive,dehghani2019universal,bae2025mor,zhu2025ouro} typically introduces auxiliary halting networks or learned routing heads penalized by FLOP regularizers. As demonstrated both in \textsc{PathStar} V1--V4 and in systems profiling, learned gates frequently collapse to early exit, suffer OOD under-allocation, and incur GPU kernel fragmentation when implemented as masked tensors. By contrast, our P2 and GCol results show that \textbf{a model's own early predictive distribution entropy ($\tprobe=2$, $\text{AUROC}>0.90$) is a zero-parameter, well-calibrated difficulty sensor} when inputs contain informative constraints. Paired with request-level or span-level batch partitioning, serving systems can run simple queries on a fast single-track pipeline while escalating high-entropy bottlenecks cleanly to batched wide-slot execution.

\subsection{Hybrid On-Demand Cognitive Modules: Respecting the 90/10 Boundary}
Integrating our negative result on \textsc{PathStar} with our positive results on Sudoku, GCol, and 3-SAT defines a clear architectural principle for LLM designers: \textbf{roughly 90\% of routine autoregressive language modeling---fluency, factual recall, monotonic narrative continuation---resembles \textsc{PathStar} rather than 3-SAT}. Deploying multi-slot width uniformly across every token and layer wastes compute and risks representational collapse. Instead, latent width belongs in \emph{hybrid on-demand cognitive branching modules}: lightweight mid-stack looped blocks triggered selectively at high-entropy planning bottlenecks---such as multi-file code architecture synthesis, formal proof branching, algebraic subgoal selection, or multi-constraint tool scheduling---before collapsing back to a single stream via Sparsemax.

\subsection{Reality Boundary, Limitations, and Open Systems Challenges}
\label{sec:limitations}
Bridging DWLB from $1.8\mathrm{M}$-parameter bidirectional CSP solvers to $7\mathrm{B}\text{--}70\mathrm{B}$ causal autoregressive LLMs faces three explicit gaps that we highlight transparently:
\begin{enumerate}[leftmargin=1.5em,itemsep=2pt]
    \item \textbf{Autoregressive cross-slot KV cache management:} In a bidirectional fixed-sequence encoder, $K$ parallel slots exist only inside a single forward pass. In an autoregressive LLM, expanding token $t$ into $K=4$ parallel hidden slots poses a KV-cache dilemma for tokens $t'>t$: storing $K$ distinct historical KV caches multiplies memory bandwidth by $K$. Three tractable remedies merit investigation: (a) \emph{collapse-before-commit}, running $K$ slots inside an intra-token latent thinking loop~\citep{geiping2025scaling} and committing only the Sparsemax-collapsed vector to the shared KV cache; (b) \emph{span-local KV caching}, isolating multi-slot KV entries within a bounded thinking block that collapses before emitting an answer token; and (c) recursive KV sharing schemes analogous to MoR~\citep{bae2025mor}.
    \item \textbf{Routing without shallow clues (the \textsc{3-SAT-16} boundary):} Our $\text{AUROC}=0.427$ result on 0-clue 3-SAT shows that early step-2 entropy fails when instances provide zero anchored deductions before deeper propagation occurs. Hybrid LLMs must therefore combine token-level entropy with mid-loop hidden-state drift monitors or external execution/verifier feedback on zero-clue search prompts.
    \item \textbf{Scale and multi-seed statistical replication:} All Sudoku, GCol, and 3-SAT experiments in this study are trained with a single random seed ($\mathrm{seed}=42$) at the $\sim 1.8\mathrm{M}$ parameter scale. While the consistency of large effect sizes ($+10.4$ to $+31.4\text{ pp}$) across three independent benchmarks strongly mitigates single-seed variance concerns, multi-seed replication and large-scale pretrained LLM integration remain essential next steps.
\end{enumerate}

\section{Related Work}
\label{sec:related}

\paragraph{Looped Transformers and Latent-Space Reasoning.}
Weight-tied Universal Transformers~\citep{dehghani2019universal} and Adaptive Computation Time~\citep{graves2016adaptive} pioneered variable-depth recurrence over sequences~\citep{vaswani2017attention}, later shown to be Turing-complete and programmable~\citep{giannou2023looped}. Recent works scale this paradigm to continuous reasoning in LLMs: Coconut~\citep{hao2024coconut} recycles hidden states to enable emergent breadth-first search without verbal tokens; Geiping et al.~\citep{geiping2025scaling} and Ouro~\citep{zhu2025ouro} scale pretraining of recurrent-depth language models up to billions of parameters; Mixture-of-Recursions~\citep{bae2025mor} routes tokens dynamically across shared recursion depths; and HRM~\citep{wang2025hrm} tackles \textsc{Sudoku-Extreme} via hierarchical multi-timescale recurrence ($27\mathrm{M}$ parameters). All of these methods scale \emph{longitudinal depth along a single residual track} at each step; DWLB introduces \emph{state-parallel width} ($K$ interacting slots under shared weights) and demonstrates both why depth alone collapses on irregular CSPs and how $1.8\mathrm{M}$-parameter models achieve up to $62.91\%$ on \textsc{Sudoku-Extreme}.

\paragraph{Mixture-of-Experts and Multi-Hypothesis Prediction.}
Sparse MoE architectures~\citep{shazeer2017outrageously,fedus2022switch} expand parameter capacity by routing tokens across distinct FFN experts before recombining them into a single hidden state per layer. DWLB instead shares the same parameters across $K$ persistent hidden states over $T$ loops. Our competitive training objective builds on Winner-Take-All / Multiple Hypothesis Prediction~\citep{rupprecht2017learning} combined with Sparsemax~\citep{martins2016sparsemax} for crisp discrete slot selection.

\paragraph{Neural Combinatorial Reasoning.}
Next-token prediction can learn brittle shortcuts on lookahead planning tasks like \textsc{PathStar}~\citep{bachmann2024pitfalls}. On non-monotonic combinatorial domains, NeuroSAT~\citep{selsam2019neurosat} introduced literal--clause bipartite message passing for Boolean satisfiability; we adapt its equivariant bipartite representation into edge-biased bidirectional Transformer attention and demonstrate the critical necessity of strict sparse non-edge masking over soft bias addition at $L=100$.

\section{Conclusion}
\label{sec:conclusion}

We introduced the Dynamic-Width Looped Block (DWLB) to investigate \textbf{latent width} as a third test-time compute scaling axis. Combining diagnostic evidence from \textsc{PathStar} with controlled iso-FLOPs and cross-task experiments across \textsc{Sudoku-Extreme}, irregular \textsc{GCol-40}, and phase-transition \textsc{3-SAT-16}, we showed that single-track longitudinal depth suffers diminishing returns or catastrophic collapse on non-monotonic CSPs, whereas state-parallel multi-slot recurrence trained with a simplified repulsion-free \texttt{CE + WTA} loss self-organizes shared deduction followed by smooth hypothesis branching and local Sparsemax assembly. Paired with an $8.4\times$ \texttt{einsum} workspace optimization and zero-parameter step-2 entropy routing, DWLB achieves dual Pareto dominance in FLOPs and real GPU wall-clock latency while illuminating a principled roadmap for integrating on-demand latent branching into future reasoning LLMs.

\bibliographystyle{plainnat}
\bibliography{references}

@inproceedings{vaswani2017attention,
  title     = {Attention Is All You Need},
  author    = {Vaswani, Ashish and Shazeer, Noam and Parmar, Niki and Uszkoreit, Jakob and Jones, Llion and Gomez, Aidan N. and Kaiser, {\L}ukasz and Polosukhin, Illia},
  booktitle = {Advances in Neural Information Processing Systems (NeurIPS)},
  year      = {2017}
}

@article{graves2016adaptive,
  title   = {Adaptive Computation Time for Recurrent Neural Networks},
  author  = {Graves, Alex},
  journal = {arXiv preprint arXiv:1603.08983},
  year    = {2016}
}

@inproceedings{dehghani2019universal,
  title     = {Universal Transformers},
  author    = {Dehghani, Mostafa and Gouws, Stephan and Vinyals, Oriol and Uszkoreit, Jakob and Kaiser, {\L}ukasz},
  booktitle = {International Conference on Learning Representations (ICLR)},
  year      = {2019}
}

@inproceedings{shazeer2017outrageously,
  title     = {Outrageously Large Neural Networks: The Sparsely-Gated Mixture-of-Experts Layer},
  author    = {Shazeer, Noam and Mirhoseini, Azalia and Maziarz, Krzysztof and Davis, Andy and Le, Quoc and Hinton, Geoffrey and Dean, Jeff},
  booktitle = {International Conference on Learning Representations (ICLR)},
  year      = {2017}
}

@article{fedus2022switch,
  title   = {Switch Transformers: Scaling to Trillion Parameter Models with Simple and Efficient Sparsity},
  author  = {Fedus, William and Zoph, Barret and Shazeer, Noam},
  journal = {Journal of Machine Learning Research (JMLR)},
  volume  = {23},
  number  = {120},
  pages   = {1--39},
  year    = {2022}
}

@inproceedings{wei2022chain,
  title     = {Chain-of-Thought Prompting Elicits Reasoning in Large Language Models},
  author    = {Wei, Jason and Wang, Xuezhi and Schuurmans, Dale and Bosma, Maarten and Ichter, Brian and Xia, Fei and Chi, Ed and Le, Quoc and Zhou, Denny},
  booktitle = {Advances in Neural Information Processing Systems (NeurIPS)},
  year      = {2022}
}

@inproceedings{yao2023tree,
  title     = {Tree of Thoughts: Deliberate Problem Solving with Large Language Models},
  author    = {Yao, Shunyu and Yu, Dian and Zhao, Jeffrey and Shafran, Izhak and Griffiths, Thomas L. and Cao, Yuan and Narasimhan, Karthik},
  booktitle = {Advances in Neural Information Processing Systems (NeurIPS)},
  year      = {2023}
}

@article{deepseek2025r1,
  title   = {{DeepSeek-R1}: Incentivizing Reasoning Capability in LLMs via Reinforcement Learning},
  author  = {{DeepSeek-AI}},
  journal = {arXiv preprint arXiv:2501.12948},
  year    = {2025}
}

@inproceedings{giannou2023looped,
  title     = {Looped Transformers as Programmable Computers},
  author    = {Giannou, Angeliki and Rajput, Shashank and Sohn, Jy-yong and Lee, Kangwook and Lee, Jason D. and Papailiopoulos, Dimitris},
  booktitle = {International Conference on Machine Learning (ICML)},
  year      = {2023}
}

@inproceedings{bachmann2024pitfalls,
  title     = {The Pitfalls of Next-Token Prediction},
  author    = {Bachmann, Gregor and Nagarajan, Vaishnavh},
  booktitle = {International Conference on Machine Learning (ICML)},
  year      = {2024}
}

@article{hao2024coconut,
  title   = {Training Large Language Models to Reason in a Continuous Latent Space},
  author  = {Hao, Shibo and Sukhbaatar, Sainbayar and Su, DiJia and Li, Xian and Hu, Zhiting and Weston, Jason and Tian, Yuandong},
  journal = {arXiv preprint arXiv:2412.06769},
  year    = {2024}
}

@inproceedings{geiping2025scaling,
  title     = {Scaling up Test-Time Compute with Latent Reasoning: A Recurrent Depth Approach},
  author    = {Geiping, Jonas and McLeish, Sean and Jain, Neel and Kirchenbauer, John and Singh, Siddharth and Bartoldson, Brian R. and Kailkhura, Bhavya and Bhatele, Abhinav and Goldstein, Tom},
  booktitle = {Advances in Neural Information Processing Systems (NeurIPS)},
  year      = {2025}
}

@article{wang2025hrm,
  title   = {Hierarchical Reasoning Model},
  author  = {Wang, Guan and Li, Jin and Sun, Yuhao and Chen, Xing and Liu, Changling and Wu, Yue and Lu, Meng and Song, Sen and Yadkori, Yasin Abbasi},
  journal = {arXiv preprint arXiv:2506.21734},
  year    = {2025}
}

@inproceedings{bae2025mor,
  title     = {Mixture-of-Recursions: Learning Dynamic Recursive Depths for Adaptive Token-Level Computation},
  author    = {Bae, Sangmin and Kim, Yujin and Bayat, Reza and Kim, Sungnyun and Ha, Jiyoun and Schuster, Tal and Fisch, Adam and Harutyunyan, Hrayr and Ji, Ziwei and Courville, Aaron and Yun, Se-Young},
  booktitle = {Advances in Neural Information Processing Systems (NeurIPS)},
  year      = {2025}
}

@article{zhu2025ouro,
  title   = {Scaling Latent Reasoning via Looped Language Models},
  author  = {Zhu, Rui-Jie and Wang, Zixuan and Hua, Kai and Zhang, Tianyu and Li, Ziniu and Que, Haoran and Wei, Boyi and Wen, Zixin and Yin, Fan and Xing, He and others},
  journal = {arXiv preprint arXiv:2510.25741},
  year    = {2025}
}

@inproceedings{martins2016sparsemax,
  title     = {From Softmax to Sparsemax: A Sparse Model of Attention and Multi-Label Classification},
  author    = {Martins, Andr{\'e} F. T. and Astudillo, Ram{\'o}n Fern{\'a}ndez},
  booktitle = {International Conference on Machine Learning (ICML)},
  year      = {2016}
}

@inproceedings{rupprecht2017learning,
  title     = {Learning in an Uncertain World: Representing Ambiguity Through Multiple Hypotheses},
  author    = {Rupprecht, Christian and Laina, Iro and DiPietro, Robert and Baust, Maximilian and Tombari, Federico and Navab, Nassir and Hager, Gregory D.},
  booktitle = {IEEE International Conference on Computer Vision (ICCV)},
  year      = {2017}
}

@inproceedings{selsam2019neurosat,
  title     = {Learning a {SAT} Solver from Single-Bit Supervision},
  author    = {Selsam, Daniel and Lamm, Matthew and B{\"u}nz, Benedikt and Liang, Percy and de Moura, Leonardo and Dill, David L.},
  booktitle = {International Conference on Learning Representations (ICLR)},
  year      = {2019}
}

@inproceedings{dao2022flashattention,
  title     = {{FlashAttention}: Fast and Memory-Efficient Exact Attention with IO-Awareness},
  author    = {Dao, Tri and Fu, Daniel Y. and Ermon, Stefano and Rudra, Atri and R{\'e}, Christopher},
  booktitle = {Advances in Neural Information Processing Systems (NeurIPS)},
  year      = {2022}
}

\appendix
\section{Complete \textsc{PathStar} Diagnostic Results (Phase-1 to V4)}
\label{app:pathstar}

In \textsc{PathStar}~\citep{bachmann2024pitfalls}, models are trained on $100{,}000$ graphs with $B \in \{2,3,4\}$ arms and arm length $L \in \{2,3,4\}$ (\texttt{max\_node\_id=64}, $d_{\mathrm{model}}=512$, $8$ heads, $n_{\mathrm{loop}}=2$, $T_{\max}=8$; vs.\ 16-layer $50.38\mathrm{M}$ standard causal Transformer baseline). Across four iterative tuning rounds (Phase-1 $\to$ V4, adding \texttt{CrossSlotWorkspace} in V2, bounded \texttt{slot\_emb} + inactive slot synchronization in V3, and gradient-detached cost-warmed gating in V4), no multi-slot configuration ever outperformed the single-track \texttt{fixed\_looped\_v2} baseline ($60.26\%$ OOD-Width EM across $5{,}000$ graphs covering $B \in \{5,6,7,8\} \times L \in \{2,3,4\}$). Tables~\ref{tab:pathstar_full} and~\ref{tab:pathstar_oodw} report the full Phase-1 to V4 metrics and OOD-Width breakdown.

\begin{table}[ht]
\centering
\caption{\textbf{Full PathStar Evolution (Phase-1 to V4).} All multi-slot and learned-gate variants either fail to converge OOD or collapse functionally back to single-track ($K_{\mathrm{eff}}=1.00$ in \texttt{dwlb\_v3/v4}; cosine $1.000$ in \texttt{static\_multi\_slot\_v3}).}
\label{tab:pathstar_full}
\resizebox{\textwidth}{!}{%
\setlength{\tabcolsep}{4pt}
\begin{tabular}{llrrrrrrrrrr}
\toprule
\textbf{Experiment} & \textbf{Round} & \textbf{Params} & \textbf{ID EM} & \textbf{OOD-D} & \textbf{OOD-W} & \textbf{DeadEnd} & $\Keff$ & $\Teff$ & \textbf{MFLOP/tok} & \textbf{ms/bat} \\
\midrule
\texttt{standard\_transformer} & P1 & 50,384,384 & 86.20\% & 0.00\% & 13.22\% & 4.58\% & 1.00 & 16.00 & 102.93 & 183.5 \\
\texttt{fixed\_looped} & P1 & 6,592,000 & 100.00\% & 3.02\% & 54.70\% & 18.76\% & 1.00 & 8.00 & 107.12 & 184.6 \\
\texttt{dynamic\_depth\_looped} & P1 & 6,592,513 & 98.12\% & 0.00\% & 16.54\% & 8.60\% & 1.00 & 1.17 & 15.69 & 202.0 \\
\texttt{static\_multi\_slot} & P1 & 6,594,561 & 83.24\% & 0.00\% & 3.28\% & 0.16\% & 4.00 & 8.00 & 412.03 & 462.5 \\
\texttt{dwlb} & P1 & 6,661,253 & 76.16\% & 0.00\% & 3.80\% & 1.00\% & 1.37 & 1.45 & 26.39 & 650.2 \\
\midrule
\texttt{fixed\_looped\_v2} & V2 & 6,592,000 & 100.00\% & 15.44\% & \textbf{60.26\%} & \textbf{26.68\%} & 1.00 & 8.00 & 107.12 & 171.6 \\
\texttt{static\_multi\_slot\_v2} & V2 & 7,119,874 & 100.00\% & 0.00\% & 20.28\% & 0.50\% & 4.00 & 8.00 & 412.03 & 690.5 \\
\texttt{static\_multi\_slot\_v3} & V3 & 7,119,874 & 99.96\% & 0.02\% & 21.72\% & 2.80\% & 4.00 & 8.00 & 412.03 & 717.7 \\
\texttt{dwlb\_v3} & V3 & 7,186,571 & 88.46\% & 0.72\% & 25.12\% & 2.84\% & 1.00 & 8.00 & 105.08 & 784.8 \\
\texttt{dwlb\_v4} & V4 & 7,186,571 & 99.92\% & 0.02\% & 37.42\% & 3.52\% & 1.00 & 8.00 & 105.08 & 833.7 \\
\bottomrule
\end{tabular}}
\end{table}

\begin{table}[ht]
\centering
\caption{\textbf{PathStar OOD-Width EM Breakdown across Branching Factor $B \in \{5..8\}$ and Length $L \in \{2..4\}$ (5,000 samples).}}
\label{tab:pathstar_oodw}
\resizebox{\textwidth}{!}{%
\setlength{\tabcolsep}{4pt}
\begin{tabular}{lrrrrrrrrrrrr}
\toprule
\textbf{Experiment} & \textbf{B5L2} & \textbf{B5L3} & \textbf{B5L4} & \textbf{B6L2} & \textbf{B6L3} & \textbf{B6L4} & \textbf{B7L2} & \textbf{B7L3} & \textbf{B7L4} & \textbf{B8L2} & \textbf{B8L3} & \textbf{B8L4} \\
\midrule
\texttt{fixed\_looped\_v2} & 99.8\% & 92.1\% & 23.8\% & 99.5\% & 76.6\% & 14.7\% & 97.8\% & 61.0\% & 9.0\% & 91.2\% & 51.1\% & 4.7\% \\
\texttt{static\_multi\_slot\_v2} & 5.3\% & 82.9\% & 0.0\% & 1.6\% & 72.7\% & 0.0\% & 1.0\% & 49.6\% & 0.0\% & 0.7\% & 32.5\% & 0.0\% \\
\texttt{static\_multi\_slot\_v3} & 45.1\% & 78.7\% & 8.5\% & 32.1\% & 41.3\% & 6.0\% & 8.7\% & 18.2\% & 4.6\% & 2.2\% & 8.6\% & 4.5\% \\
\texttt{dwlb\_v3} & 79.1\% & 15.2\% & 5.2\% & 65.7\% & 15.1\% & 3.2\% & 52.1\% & 8.2\% & 0.4\% & 46.3\% & 7.4\% & 0.3\% \\
\texttt{dwlb\_v4} & 63.3\% & 77.3\% & 3.1\% & 68.2\% & 47.8\% & 1.6\% & 65.1\% & 37.3\% & 0.7\% & 70.3\% & 13.3\% & 0.3\% \\
\bottomrule
\end{tabular}}
\end{table}

\section{Hyperparameters and Dataset Construction Protocols}
\label{app:hyperparams}

Table~\ref{tab:hparams} summarizes the shared architectural and optimization hyperparameters for Sudoku-Extreme, GCol-40, and 3-SAT-16. All models are trained in PyTorch using \texttt{torch.compile} and \texttt{bfloat16} mixed precision on an NVIDIA RTX PRO 5000 (72 GB). Both P3 CSP datasets (GCol-40 and 3-SAT-16) were generated from scratch using an OpenMP C++17 parallel solver verifying unique solvability and zero train/test canonical hash collision in pure Python.

\begin{table}[ht]
\centering
\caption{\textbf{Training \& Architectural Hyperparameters across CSP Benchmarks.}}
\label{tab:hparams}
\resizebox{\textwidth}{!}{%
\begin{tabular}{lccc}
\toprule
\textbf{Hyperparameter} & \textbf{Sudoku-Extreme} & \textbf{GCol-40} & \textbf{3-SAT-16} \\
\midrule
Train / Test Samples & 200,000 / 8,000 & 100,000 / 4,000 & 100,000 / 4,000 \\
Sequence Length $L$ / Classes $C$ & 81 / 9 & 40 / 4 & 100 ($2n{+}m$) / 2 \\
Attention Topology & Full Bidirectional & 3-Type Edge-Biased & Strict Sparse Bipartite (4 types) \\
$d_{\mathrm{model}}$ / $n_{\mathrm{heads}}$ / $n_{\mathrm{loop}}$ & 256 / 4 / 2 & 256 / 4 / 2 & 256 / 4 / 2 \\
Base Steps $T$ / Slots $K$ / $\tprobe$ & 12 / 4 / 2 & 12 / 4 / 2 & 12 / 4 / 2 \\
Workspace Dim $d_{\mathrm{ws}}$ / Heads & 128 / 4 & 128 / 4 & 128 / 4 \\
Slot Bias Scale $s_{\mathrm{slot}}$ / Soft-WTA $\epsilon$ & 0.5 / 0.20 & 0.5 / 0.20 & 0.5 / 0.20 \\
Loss Weights ($\lambda_{\mathrm{wta}}, \lambda_{\mathrm{rep}}, \lambda_{k1}, \lambda_{\mathrm{probe}}$) & 0.20 / 0.0$^*$ / 0.25 / 0.10 & 0.20 / 0.0 / 0.25 / 0.10 & 0.20 / 0.0 / 0.25 / 0.10 \\
Optimizer / Peak LR $\to$ Min LR & AdamW ($5{\times}10^{-4}\!\to\!5{\times}10^{-5}$) & AdamW ($5{\times}10^{-4}\!\to\!5{\times}10^{-5}$) & AdamW ($5{\times}10^{-4}\!\to\!5{\times}10^{-5}$) \\
Warmup / Max Steps / Batch Size & 500 / 15,000 / 256 & 400 / 10,000 / 256 & 400 / 10,000 / 256 \\
\bottomrule
\multicolumn{4}{l}{\footnotesize $^*$ P0 \texttt{sudoku\_static\_multi\_slot} used $\lambda_{\mathrm{rep}}=0.05$; P1/P2/P3 adopt $\lambda_{\mathrm{rep}}=0.0$.}
\end{tabular}}
\end{table}

\section{Complete DWLB \texorpdfstring{$\tau$}{tau}-Sweep Pareto Tables}
\label{app:sweeps}

Tables~\ref{tab:sweep_sudoku}--\ref{tab:sweep_3sat} record all 12 evaluated entropy thresholds $\tau$ for Sudoku-Extreme, GCol-40, and 3-SAT-16 alongside their bucket-wise effective slot counts $\Keff$ (Easy/Medium/Hard/Extreme), GFLOPs per instance, solve rates, and eager vs.\ compiled batch latency.

\begin{table}[ht]
\centering
\caption{\textbf{Complete 12-Point DWLB Sweep on Sudoku-Extreme (8,000 Mixed Stream, Probe AUROC $= 0.9098$).}}
\label{tab:sweep_sudoku}
\resizebox{\textwidth}{!}{%
\begin{tabular}{rcrrrrrrrrrr}
\toprule
$\tau$ & $\Keff$ (E / M / H / X) & \textbf{GFLOPs} & \textbf{Overall} & \textbf{Easy} & \textbf{Med.} & \textbf{Hard} & \textbf{Ext.} & \textbf{Blank Acc} & \textbf{Eager ms} & \textbf{Comp. ms} \\
\midrule
0.000 & 4.00 (4.00 / 4.00 / 4.00 / 4.00) & 12.13 & 62.91\% & 94.60\% & 69.80\% & 41.15\% & 46.10\% & 85.03\% & 55.1 & 39.9 \\
0.300 & 3.86 (3.46 / 4.00 / 4.00 / 4.00) & 11.73 & 62.91\% & 94.60\% & 69.80\% & 41.15\% & 46.10\% & 85.03\% & 54.2 & 39.3 \\
0.420 & 3.76 (3.26 / 3.77 / 4.00 / 4.00) & 11.41 & 62.08\% & 94.35\% & 66.70\% & 41.15\% & 46.10\% & 84.83\% & 52.0 & 38.0 \\
0.450 & 3.43 (2.65 / 3.10 / 3.99 / 4.00) & 10.45 & 59.60\% & 92.75\% & 58.45\% & 41.10\% & 46.10\% & 84.13\% & 44.7 & 33.9 \\
0.470 & 3.10 (2.04 / 2.44 / 3.95 / 3.97) & 9.46 & 56.88\% & 91.10\% & 49.70\% & 40.75\% & 45.95\% & 83.46\% & 38.6 & 29.8 \\
0.490 & 2.75 (1.53 / 1.93 / 3.76 / 3.77) & 8.41 & 54.25\% & 88.90\% & 44.05\% & 39.45\% & 44.60\% & 82.72\% & 33.0 & 25.9 \\
0.505 & 2.48 (1.31 / 1.67 / 3.47 / 3.48) & 7.63 & 52.24\% & 87.55\% & 41.75\% & 37.30\% & 42.35\% & 82.20\% & 28.8 & 22.7 \\
0.520 & 2.28 (1.21 / 1.53 / 3.17 / 3.21) & 7.03 & 50.85\% & 86.80\% & 40.55\% & 35.55\% & 40.50\% & 81.86\% & 25.7 & 19.8 \\
0.540 & 1.90 (1.20 / 1.38 / 2.42 / 2.60) & 5.90 & 48.83\% & 86.70\% & 39.40\% & 31.85\% & 37.35\% & 80.89\% & 21.0 & 16.0 \\
0.560 & 1.33 (1.19 / 1.14 / 1.43 / 1.55) & 4.21 & 45.41\% & 86.65\% & 38.20\% & 25.70\% & 31.10\% & 79.37\% & 14.3 & 11.1 \\
0.600 & 1.06 (1.19 / 1.04 / 1.00 / 1.00) & 3.41 & 43.41\% & 86.65\% & 37.75\% & 22.70\% & 26.55\% & 78.56\% & 11.5 & 9.1 \\
1.000 & 1.00 (1.00 / 1.00 / 1.00 / 1.00) & 3.23 & 43.05\% & 85.70\% & 37.30\% & 22.65\% & 26.55\% & 78.36\% & 10.1 & 7.9 \\
\bottomrule
\end{tabular}}
\end{table}

\begin{table}[ht]
\centering
\caption{\textbf{Complete 12-Point DWLB Sweep on GCol-40 (4,000 Mixed Stream, Probe AUROC $= 0.9186$).}}
\label{tab:sweep_gcol}
\resizebox{\textwidth}{!}{%
\begin{tabular}{rcrrrrrrrrrr}
\toprule
$\tau$ & $\Keff$ (E / M / H / X) & \textbf{GFLOPs} & \textbf{Solved \%} & \textbf{Easy} & \textbf{Med.} & \textbf{Hard} & \textbf{Ext.} & \textbf{Dec Acc} & \textbf{Eager ms} & \textbf{Comp. ms} \\
\midrule
0.0000 & 4.00 (4.00 / 4.00 / 4.00 / 4.00) & 5.85 & 98.55\% & 100.00\% & 99.90\% & 99.10\% & 95.20\% & 99.58\% & 24.8 & 19.7 \\
0.0530 & 3.96 (3.87 / 3.99 / 4.00 / 4.00) & 5.80 & 98.55\% & 100.00\% & 99.90\% & 99.10\% & 95.20\% & 99.58\% & 25.9 & 20.2 \\
0.0871 & 3.87 (3.52 / 3.97 / 3.99 / 4.00) & 5.67 & 98.55\% & 100.00\% & 99.90\% & 99.10\% & 95.20\% & 99.58\% & 25.4 & 19.6 \\
0.1218 & 3.76 (3.11 / 3.94 / 3.98 / 4.00) & 5.50 & 98.55\% & 100.00\% & 99.90\% & 99.10\% & 95.20\% & 99.58\% & 24.4 & 18.7 \\
0.1544 & 3.60 (2.62 / 3.85 / 3.93 / 4.00) & 5.28 & 98.55\% & 100.00\% & 99.90\% & 99.10\% & 95.20\% & 99.58\% & 23.1 & 17.7 \\
0.1794 & 3.48 (2.34 / 3.71 / 3.87 / 3.99) & 5.11 & 98.55\% & 100.00\% & 99.90\% & 99.10\% & 95.20\% & 99.58\% & 22.0 & 16.9 \\
0.2102 & 3.29 (1.97 / 3.45 / 3.77 / 3.97) & 4.84 & 98.52\% & 99.90\% & 99.90\% & 99.10\% & 95.20\% & 99.58\% & 20.5 & 15.9 \\
0.2381 & 3.08 (1.73 / 3.14 / 3.57 / 3.89) & 4.53 & 98.42\% & 99.80\% & 99.80\% & 98.90\% & 95.20\% & 99.56\% & 18.8 & 14.6 \\
0.2724 & 2.79 (1.46 / 2.64 / 3.27 / 3.78) & 4.12 & 98.32\% & 99.80\% & 99.60\% & 98.80\% & 95.10\% & 99.53\% & 17.0 & 13.4 \\
0.3181 & 2.40 (1.26 / 2.10 / 2.71 / 3.52) & 3.56 & 98.02\% & 99.80\% & 99.50\% & 97.90\% & 94.90\% & 99.44\% & 14.4 & 11.4 \\
0.3996 & 1.69 (1.05 / 1.43 / 1.71 / 2.57) & 2.54 & 96.30\% & 99.50\% & 98.60\% & 95.00\% & 92.10\% & 99.05\% & 10.4 & 8.4 \\
1.0000 & 1.00 (1.00 / 1.00 / 1.00 / 1.00) & 1.55 & 93.38\% & 99.20\% & 97.80\% & 92.60\% & 83.90\% & 98.12\% & 5.6 & 4.7 \\
\bottomrule
\end{tabular}}
\end{table}

\begin{table}[ht]
\centering
\caption{\textbf{Complete 12-Point DWLB Sweep on 3-SAT-16 (4,000 Mixed Stream, Probe AUROC $= 0.4272$).}}
\label{tab:sweep_3sat}
\resizebox{\textwidth}{!}{%
\begin{tabular}{rcrrrrrrrrrr}
\toprule
$\tau$ & $\Keff$ (E / M / H / X) & \textbf{GFLOPs} & \textbf{Solved \%} & \textbf{Easy} & \textbf{Med.} & \textbf{Hard} & \textbf{Ext.} & \textbf{Dec Acc} & \textbf{Eager ms} & \textbf{Comp. ms} \\
\midrule
0.0000 & 4.00 (4.00 / 4.00 / 4.00 / 4.00) & 15.14 & 93.50\% & 94.50\% & 94.10\% & 93.30\% & 92.10\% & 98.25\% & 82.6 & 58.5 \\
0.7768 & 3.79 (3.86 / 3.83 / 3.86 / 3.62) & 14.38 & 90.95\% & 92.90\% & 91.90\% & 91.30\% & 87.70\% & 97.43\% & 78.8 & 56.0 \\
0.8094 & 3.44 (3.57 / 3.53 / 3.50 / 3.14) & 13.05 & 85.92\% & 88.10\% & 88.10\% & 86.40\% & 81.10\% & 95.81\% & 69.0 & 50.3 \\
0.8258 & 3.12 (3.26 / 3.22 / 3.18 / 2.81) & 11.88 & 81.97\% & 84.00\% & 85.00\% & 81.50\% & 77.40\% & 94.46\% & 60.6 & 45.5 \\
0.8384 & 2.83 (2.98 / 2.92 / 2.91 / 2.53) & 10.82 & 78.62\% & 80.10\% & 81.60\% & 79.00\% & 73.80\% & 93.52\% & 52.7 & 40.9 \\
0.8496 & 2.57 (2.72 / 2.67 / 2.65 / 2.25) & 9.84 & 75.20\% & 77.00\% & 78.50\% & 75.20\% & 70.10\% & 92.33\% & 45.9 & 36.5 \\
0.8614 & 2.29 (2.44 / 2.36 / 2.38 / 1.97) & 8.79 & 71.67\% & 72.40\% & 75.40\% & 72.00\% & 66.90\% & 91.08\% & 39.5 & 32.0 \\
0.8708 & 2.02 (2.19 / 2.10 / 2.06 / 1.74) & 7.82 & 68.62\% & 69.10\% & 73.10\% & 68.10\% & 64.20\% & 89.94\% & 34.2 & 27.6 \\
0.8821 & 1.73 (1.90 / 1.75 / 1.76 / 1.52) & 6.75 & 65.20\% & 65.10\% & 68.70\% & 65.20\% & 61.80\% & 88.83\% & 28.6 & 23.3 \\
0.8986 & 1.42 (1.58 / 1.43 / 1.41 / 1.28) & 5.61 & 61.22\% & 59.80\% & 64.70\% & 60.90\% & 59.50\% & 87.50\% & 23.7 & 19.7 \\
0.9188 & 1.17 (1.26 / 1.17 / 1.15 / 1.08) & 4.64 & 57.60\% & 55.50\% & 61.50\% & 56.50\% & 56.90\% & 86.24\% & 19.6 & 16.4 \\
1.0000 & 1.00 (1.00 / 1.00 / 1.00 / 1.00) & 4.03 & 55.38\% & 52.20\% & 58.90\% & 54.40\% & 56.00\% & 85.45\% & 15.7 & 13.6 \\
\bottomrule
\end{tabular}}
\end{table}

\section{Detailed Step-by-Step Probe Trajectories}
\label{app:probes}

Table~\ref{tab:probe_curves} gives the exact step-wise off-diagonal slot cosine similarities ($t = 1 \dots 11$) recorded on $1{,}000$ \emph{Extreme} instances across all P1 Sudoku ablations as well as P3 \textsc{GCol-40} and \textsc{3-SAT-16}. Removing explicit repulsion produces the same smooth two-phase trajectory across every benchmark.

\begin{table}[h]
\centering
\caption{\textbf{Exact Step-by-Step Inter-Slot Cosine Similarity ($t=1 \dots 11$) on \emph{Extreme} Buckets.}}
\label{tab:probe_curves}
\scriptsize
\setlength{\tabcolsep}{3.5pt}
\begin{tabular}{lrrrrrrrrrrr}
\toprule
\textbf{Model} & $t{=}1$ & $t{=}2$ & $t{=}3$ & $t{=}4$ & $t{=}5$ & $t{=}6$ & $t{=}7$ & $t{=}8$ & $t{=}9$ & $t{=}10$ & $t{=}11$ \\
\midrule
\textsc{Sudoku} \texttt{Full} ($\lambda_{\mathrm{rep}}{=}0.05$) & 0.760 & 0.701 & 0.681 & 0.664 & 0.654 & 0.646 & 0.637 & 0.623 & 0.602 & 0.572 & 0.564 \\
\textsc{Sudoku} \texttt{no\_ws} & 0.695 & 0.662 & 0.662 & 0.667 & 0.674 & 0.682 & 0.688 & 0.690 & 0.688 & 0.675 & 0.661 \\
\textsc{Sudoku} \texttt{softmax} & 0.642 & 0.520 & 0.495 & 0.471 & 0.455 & 0.442 & 0.431 & 0.426 & 0.422 & 0.428 & 0.467 \\
\textsc{Sudoku} \texttt{no\_wta} & 0.270 & 0.159 & 0.092 & 0.055 & 0.039 & 0.030 & 0.026 & 0.023 & 0.018 & 0.012 & 0.019 \\
\textbf{Sudoku \texttt{no\_rep}} & \textbf{0.970} & \textbf{0.958} & \textbf{0.953} & \textbf{0.948} & \textbf{0.936} & \textbf{0.916} & \textbf{0.890} & \textbf{0.858} & \textbf{0.824} & \textbf{0.791} & \textbf{0.769} \\
\textbf{GCol-40} ($\lambda_{\mathrm{rep}}{=}0$) & \textbf{0.997} & \textbf{0.987} & \textbf{0.962} & \textbf{0.948} & \textbf{0.902} & \textbf{0.838} & \textbf{0.792} & \textbf{0.746} & \textbf{0.713} & \textbf{0.693} & \textbf{0.681} \\
\textbf{3-SAT-16} ($\lambda_{\mathrm{rep}}{=}0$) & \textbf{0.993} & \textbf{0.971} & \textbf{0.944} & \textbf{0.913} & \textbf{0.886} & \textbf{0.857} & \textbf{0.825} & \textbf{0.785} & \textbf{0.734} & \textbf{0.672} & \textbf{0.618} \\
\bottomrule
\end{tabular}
\end{table}

\end{document}